\documentclass[manuscript,screen,review=false]{acmart}

\usepackage[utf8]{inputenc}

\usepackage[T1]{fontenc}
\usepackage{graphicx}
\usepackage{subcaption}
\usepackage{color}
\usepackage{textcomp}
\usepackage{newunicodechar}
\newunicodechar{，}{,}
\usepackage{csquotes}
\usepackage{hyperref}

\usepackage{caption} 
\usepackage{tabularx}
\usepackage{float}
\usepackage{array}  
\usepackage{booktabs} 
\usepackage{multirow}
\usepackage{makecell}
\usepackage{arydshln} 
\usepackage{todonotes}
\usepackage{eurosym}
\usepackage{algorithm}
\usepackage{algpseudocode}

\usepackage{siunitx}
\AtBeginDocument{%
  }

\begin{document}

\title{Beyond Decodability: Understanding LLM-Generated Affective Touch for Human–Robot Interaction}




\author{Qiaoqiao Ren}
\email{qren@kth.se}
\orcid{1234-5678-9012}
\affiliation{%
  \institution{KTH Royal Institute of Technology, Sweden; IDLab-AIRO, Ghent University -- imec}
  \city{}
  \country{Belgium}
}

\author{Yuanbo Hou}
\email{yuanbo.hou@eng.ox.ac.uk}
\affiliation{%
  \institution{Department of Engineering Science, University of Oxford}
  \city{}
  \country{The United Kingdom}}

\author{Chuang Yu}
\affiliation{%
  \institution{UCL Interaction Centre, University College London}
  \city{}
  \country{The United Kingdom}
}

\author{Nadia Bianchi-Berthouze }
\affiliation{%
  \institution{UCL Interaction Centre, University College London}
  \city{}
  \country{The United Kingdom}
}

\author{Madeline Balaam}
\affiliation{%
 \institution{KTH Royal Institute of Technology}
 \city{}
 \state{}
 \country{Sweden}}

\author{Tony Belpaeme}
\affiliation{%
  \institution{IDLab-AIRO, Ghent University -- imec}
  \city{}
  \state{}
  \country{Belgium}}



\begin{abstract}

Touch is a fundamental yet understudied channel of affective communication in human–robot interaction. This work investigates whether large language models (LLMs) can generate pressure-based tactile patterns that convey emotions and touch gestures when rendered through vibration, and how these patterns compare with human-produced touch. We developed a wearable sleeve with a 5 × 5 motor array and a two-stage prompting pipeline to generate 10-second tactile sequences. In Study 1, 32 participants decoded six of ten emotional expressions and all six touch gestures significantly above chance, demonstrating the potential of LLM-generated touch for affective and gestural communication. Study 2 examines the structural similarities and differences between LLM-generated and human-produced pressure patterns through feature-level comparisons. The results reveal distinct feature transformation patterns for emotions and gestures, suggesting that language-driven tactile generation selectively reshapes, rather than simply reproduces, human-produced touch. Building on these findings, we propose a semantic decomposition framework that separates affective intent, interaction generation, and actuator-specific rendering. This work moves beyond perceptual decodability to examine the representational characteristics of language-driven tactile generation and their implications for designing affective human–robot interaction.

\end{abstract}




\maketitle

\section{Introduction}\label{section_1}

Emotion is central to human communication, influencing interactions, decision-making, and relationships \cite{assunccao2022overview}, and touch is one of the fundamental modalities to communicate emotions. As interactive technologies and social robots become increasingly embedded in daily life, enabling machines to communicate affective states in ways that feel intuitive to humans has become an important challenge \cite{olugbade2023touch}. One promising approach is using haptic feedback, particularly vibration, to convey emotional states. Vibration is an intuitive and non-verbal channel that can convey a range of emotional cues \cite{mazzoni2015does}, making it a valuable tool for enriching communication in digital systems where the use of traditional sensory modalities, such as vision and sound, may be limited \cite{loomis2007functional}. Haptic devices have long been explored for their role in augmenting emotional communication. Early studies demonstrated the ability of vibrations to convey basic emotions, such as happiness or sadness, through simple intensity modulation \cite{eid2015affective}. Researchers developed wearable haptic devices to convey emotional states, finding moderate success in user decoding, particularly for high-arousal emotions \cite{olugbade2023touch}. Similarly, Salminen \cite{salminen2015emotional} used force feedback and skin stretch to evoke emotional responses, demonstrating that tactile communication could enhance immersion and empathy in digital environments. However, these approaches often rely on manually designed vibration patterns. The design space of vibrotactile signals grows combinatorially with parameters such as intensity, duration, rhythm, and spatial distribution, making systematic exploration difficult. Designing and validating patterns, therefore, requires extensive iterative testing with human participants, which is time-consuming and labour-intensive. Moreover, patterns tuned for a specific device or actuator configuration often do not transfer well across different hardware setups, requiring redesign when the device or parameters change. Russell's circumplex model of emotions \cite{russell1980circumplex}, which quantifies emotions along valence and arousal dimensions, provides a useful framework for designing haptic feedback systems. Studies have used this model to map emotions to haptic parameters such as vibration intensity, rhythm, and duration, enabling more structured approaches to haptic communication \cite{teyssier2020conveying}. 


\begin{figure*}
\centering
\begin{subfigure}{0.45\textwidth}
    \centering
    \includegraphics[height=5.2cm]{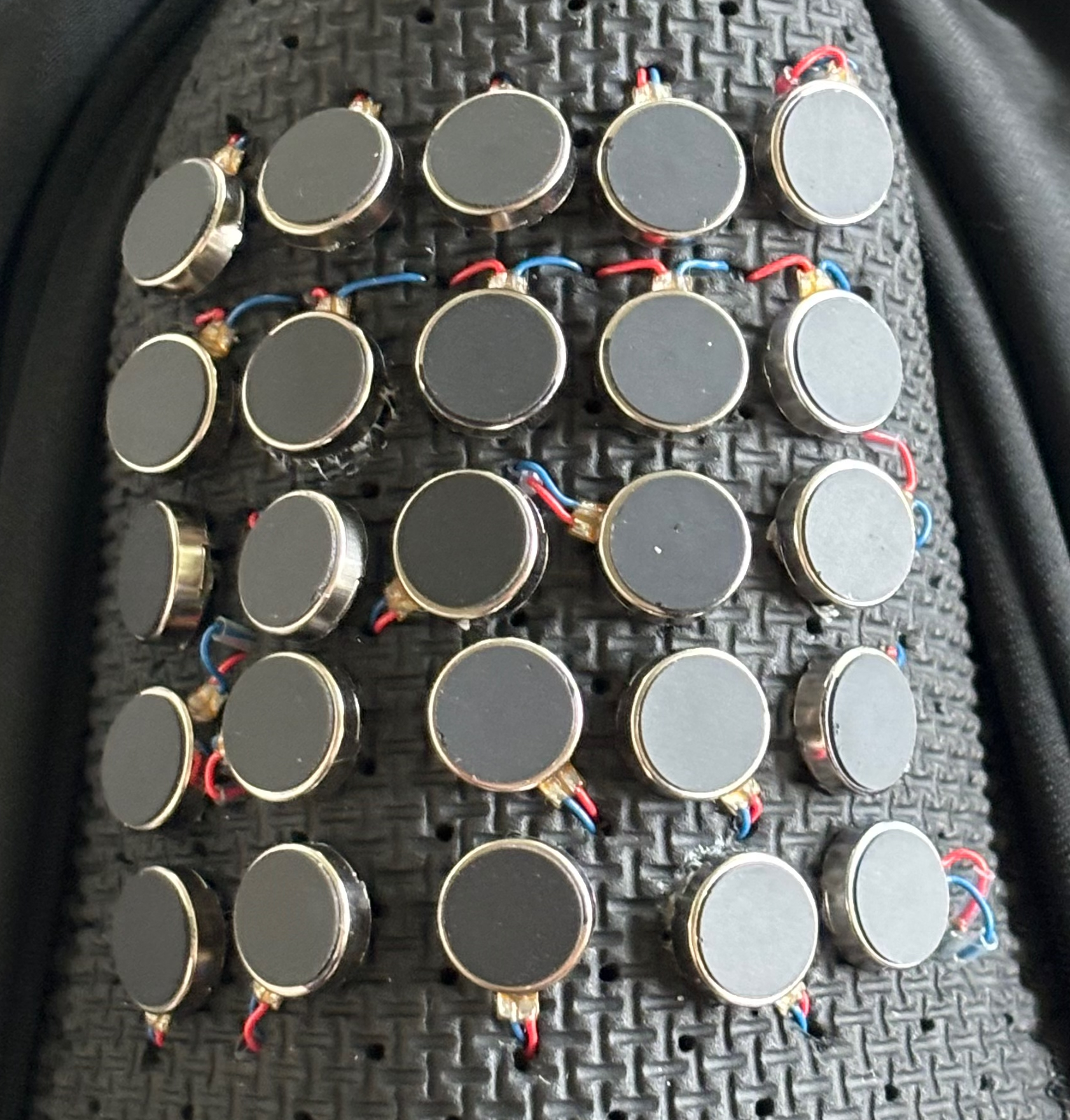}
\caption{Vibration motors distribution.}
    \label{fig:motors1}
\end{subfigure}
\begin{subfigure}{0.45\textwidth}
    \centering
    \includegraphics[height=5.2cm]{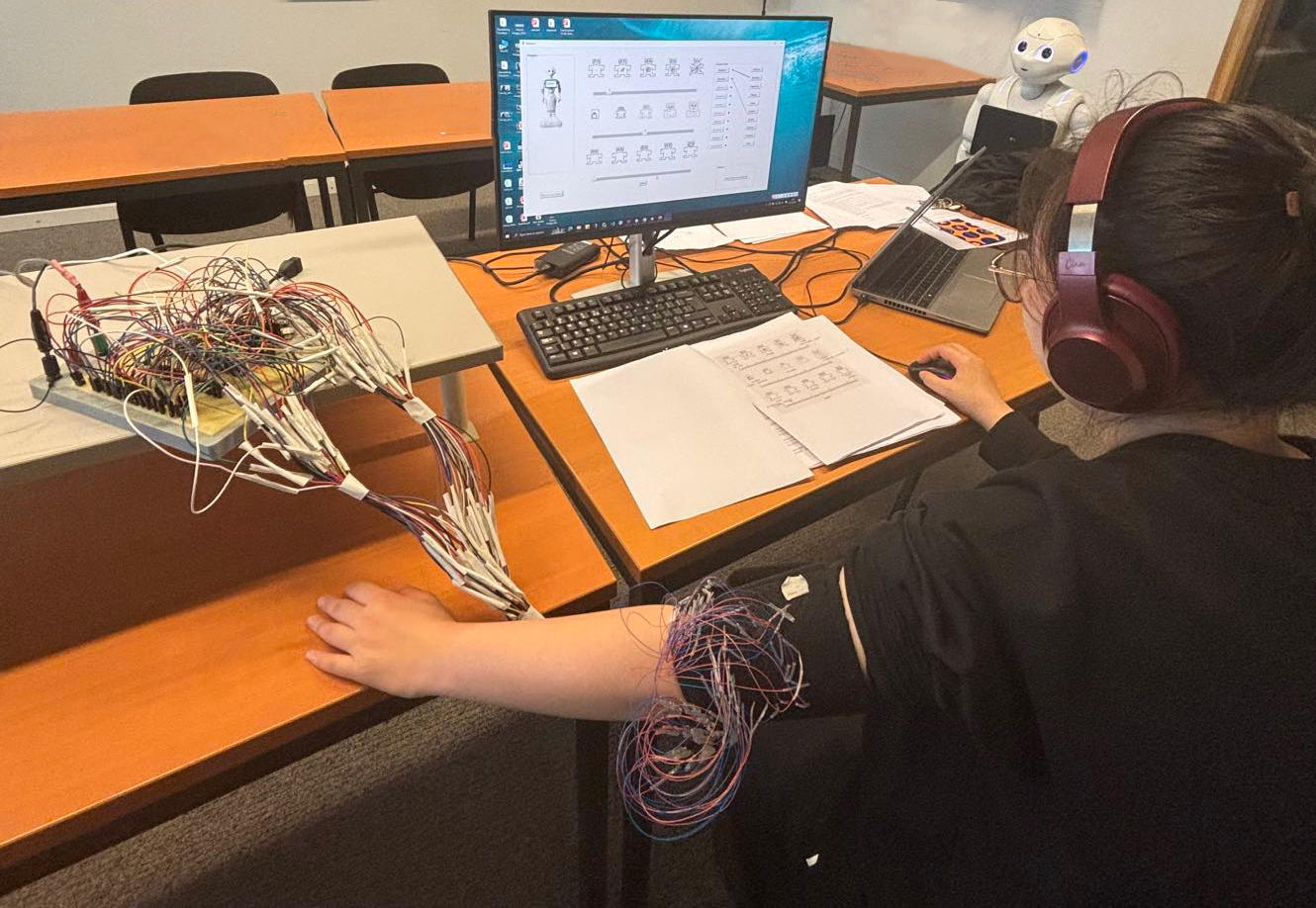}
    \caption{Convey emotions to the participants.}
    \label{fig:interaction}
\end{subfigure}
\caption{Experimental setup.}
\label{fig:experimentalsetup}
\end{figure*}

The application of AI in emotion communication has been explored in visual and auditory modalities \cite{shoumy2020multimodal}, but its integration into haptic systems remains relatively underdeveloped \cite{giri2021application}. Traditional approaches for generating tactile patterns often rely on non-AI methods, such as heuristic-based systems \cite{saket2013designing, mathew2005vsmileys}. These methods have primarily focused on understanding how features, such as vibration frequency, amplitude, and duration, influence participants' perceptions of arousal and valence \cite{seifi2013first}. While insightful, these methods have primarily focused on understanding how features such as vibration frequency, amplitude, and duration influence participants' perceptions of arousal and valence \cite{seifi2013first}. However, these approaches remain constrained by hardware-dependent factors, including differences in actuator properties, contact areas, and user-specific perception, which make it difficult to standardize tactile stimuli across participants \cite{schneider2017haptic}. Although more flexible design approaches, such as LLM-based pattern generation, can adapt signals to different configurations, they do not fully eliminate these underlying sources of variability. Therefore, it is still a significant challenge to reflect complex emotional expressions accurately using tactile communication. Previous studies have shown that even in human-human communication, decoding emotional signals can be inherently difficult. For example, the accuracy of emotion decoding solely based on touch between individuals in close relationships, such as couples, often falls below 50\% for a limited set of emotions \cite{thompson2011effect}.  These findings highlight the inherent ambiguity of affective touch and the challenge of designing expressive and reliable affective haptic systems. Moreover, previous studies have predominantly focused on collecting affective data directly from participants, relying on manually designed patterns that may not capture the full range of emotional nuances. Recent developments in LLMs have introduced new possibilities in this area. LLMs, with their ability to analyse large datasets, offer a powerful tool for understanding the features of emotional expressions and translating them into tactile feedback. For instance, Yu \textit{et al.} \cite{yu2024octopi} demonstrated the potential of tactile-language models in object property reasoning, bridging the gap between tactile perception and linguistic representation. Large language models have achieved strong performance across a wide range of text-based tasks by learning rich semantic representations from large-scale data \cite{zhao2024dense}. However, unlike humans, LLMs do not possess physical bodies or direct experience of tactile interaction. This raises an open question for affective computing and human–robot interaction: can LLMs leverage semantic knowledge to generate perceptually decodable affective touch patterns, and if so, what characteristics do such generated patterns exhibit? In particular, it remains unclear whether LLM-generated tactile expressions align with human touch behaviour or whether they tend to produce overly generalized patterns that differ from the variability inherent in human affective touch.

Building on this motivation, the present work explores the use of LLMs to generate vibrotactile patterns corresponding to both emotional states and touch gestures. Vibration provides a temporally precise, controllable, and easily repeatable actuation modality, enabling systematic manipulation of parameters such as frequency, amplitude, and spatial distribution. It is also technically lightweight, robust, and well-supported by existing hardware infrastructures, which makes it suitable for controlled experimental comparison and scalable deployment. In contrast, soft pneumatic pumps, while capable of producing richer and more body-conforming contact, introduce greater mechanical complexity, latency, and variability due to air flow dynamics and material deformation \cite{ali2009review}. Their inflation–deflation cycles are slower and less temporally precise, making fine-grained control and rapid pattern transitions more difficult \cite{hanafiah2020review}. For the purposes of this research, where precise timing, reproducibility, and controlled parameterization of patterns are central, vibrotactile actuation provides a more stable and experimentally tractable platform, ensuring that participants’ responses reflect their interpretation of the LLM-generated patterns themselves rather than artifacts introduced by mechanical delay or actuation variability. Our goal is to investigate whether LLM-driven tactile generation can support affective communication and to understand how such generated patterns compare with human-generated touch. To this end, we employ a wearable tactile device incorporating a 5×5 grid of vibration motors to deliver affective touch. An LLM is used to control the device, representing a novel application of language models in tactile interaction. The LLM is first prompted to analyse the tactile characteristics associated with a set of emotions (e.g., happiness, sadness, fear, anger) and touch gestures (e.g., patting, rubbing), and then to generate corresponding vibration patterns. We conduct two studies. In the first study, we conducted two sub-studies. In the first sub-study, 32 participants evaluated the perceptual decodability of the LLM-generated patterns. The focus then shifted from social gestures in the first sub-study to emotional expressions in the second. In the second study, we compare LLM-generated and human-generated vibrotactile data at the feature level to characterise their structural differences. The primary research questions addressed in this work are outlined below:

\begin{itemize}

\item Can LLM-generated pressure patterns, rendered through a vibrotactile device, be perceived by humans as conveying distinguishable emotions and touch gestures?

\item How do LLM-generated pressure-based touch patterns systematically compare with human-produced touch expressions across emotional expression and touch gestures?


\item Which tactile feature dimensions are amplified, compressed, or preserved in LLM-generated pressure-based touch patterns for emotions versus gestures, relative to human touch expressions?

\end{itemize}

\noindent\textbf{This work makes four main contributions:}
\begin{enumerate}

    \item \textbf{LLM-driven generation of affective touch.}
    We introduce a language-driven approach for generating spatiotemporal
    tactile patterns that convey emotions and touch gestures. Through a
    two-stage prompting pipeline, we translate high-level semantic
    descriptions into executable tactile sequences and render them through
    a wearable vibrotactile interface, demonstrating a method for
    generating affective touch without directly training on tactile
    sensor data.

    \item \textbf{Empirical evidence of the perceptual decodability of
    LLM-generated touch.}
    Through a controlled user study with 32 participants, we demonstrate
    that LLM-generated vibrotactile patterns can communicate
    distinguishable emotions and touch gestures. Our findings show that
    participants can identify multiple emotional expressions and tactile
    gestures above chance, while revealing differences in how affective
    and gestural information is perceived through vibration.

    \item \textbf{An empirical characterisation of how LLM-generated
    touch differs from human touch.}
    Through feature-level comparisons with human-produced tactile data,
    we reveal that LLMs preserve aspects of the relational structure of
    human touch while selectively transforming its physical
    characteristics. In particular, LLM-generated gestures emphasise
    temporal and dynamic cues while compressing force and spatial
    variation, whereas emotional expressions exhibit amplified
    intensity, duration, and dynamic contrasts. These findings identify
    distinct representational strategies for generating gestures and
    emotions, highlighting the differences between semantically
    generated tactile expressions and physically performed human touch.

    \item \textbf{A semantic decomposition framework for LLM-driven
    affective touch design.}
    Building on our empirical findings, we propose a conceptual
    framework that separates affective intent, interaction pattern
    generation, and actuator-specific rendering. The framework
    positions LLMs as semantic-to-executable translators that convert
    affective and gestural meaning into structured tactile
    representations and executable generation programs. It provides
    a foundation for developing adaptable affective touch systems
    while highlighting the need to account for actuator constraints,
    embodied interaction, and the variability of human touch.

\end{enumerate}

This manuscript substantially extends our previous Late-Breaking Report published at ACM HRI \cite{ren2025touched}, which established the initial feasibility of using LLMs to generate perceptually decodable emotional and gestural touch patterns. Beyond the original perceptual evaluation, the present work provides an expanded analysis of human decoding and introduces a new empirical study systematically comparing LLM-generated tactile patterns with human-produced touch. This comparison reveals how LLMs selectively preserve, amplify, and compress different tactile characteristics when generating emotional expressions and touch gestures. Building on these findings, we further propose a semantic decomposition framework that separates affective intent, interaction generation, and actuator-specific rendering. Together, these extensions shift the focus from demonstrating the feasibility of LLM-driven touch generation to understanding its underlying representational characteristics and their implications for affective human–robot interaction.
The paper is structured as follows. Section \ref{section_1} introduces the research motivation and formulates the central research questions. Section \ref{related_work} reviews related work on affective touch perception, computational representations of tactile interaction, and generative approaches to haptic feedback. Section \ref{3_Materials} details the materials and methods, including the vibrotactile apparatus, the LLM prompting and data generation pipeline, and the experimental design. Section \ref{4_emotion} presents Study 1, which evaluates the perceptual decodability of LLM-generated tactile patterns for both emotions and touch gestures. Section \ref{5_CM} reports the decoding results and confusion matrix analyses. Section \ref{6_com} presents Study 2, providing a feature-level comparison between LLM-generated and human-generated touch patterns. Finally, Section \ref{7_discussion} discusses the theoretical and practical implications of the findings for affective computing and human–robot interaction, and outlines directions for future research.

\section{Related work}\label{related_work}

\subsection{From Human Decoding to Computational Representations of Affective Touch}

Touch has been widely studied as a fundamental modality for emotional communication, complementing vision and audition \cite{schirmer2017emotion}. A substantial body of work has shown that humans can convey and recognise a range of emotional states and social intentions through tactile interaction, using variations in pressure, duration, rhythm, and spatial distribution \cite{hertenstein2006touch, hauser2019uncovering}. Under controlled experimental conditions, such tactile cues have been shown to support the perception of affective dimensions such as valence and arousal, as well as discrete emotional categories \cite{tsalamlal2016combining}.

In human–human tactile interaction, recognition performance varies considerably across emotions. For Ekman emotions, anger, fear, and disgust can be reliably decoded through touch, whereas happiness, sadness, and surprise are substantially more difficult to identify \cite{hertenstein2006touch}. These findings suggest that touch conveys more than simple hedonic tone or intensity and that contextual factors play a critical role in interpretation \cite{eid2015affective}. Hertenstein \textit{et al.} further demonstrated that emotions such as anger, disgust, fear, gratitude, happiness, love, sadness, and sympathy could be recognised solely through touch, with recognition rates ranging from 48\% to 83\%, while self-focused emotions (e.g., embarrassment, envy, pride) were communicated significantly less accurately \cite{hertenstein2006touch}. Subsequent work highlighted the ambiguity inherent in tactile expression: across 23 identified tactile behaviours (e.g., hugging, squeezing, shaking), no single behaviour mapped uniquely to a specific emotion. For example, stroking was observed in expressions of sadness, love, and sympathy, indicating that tactile behaviours must be interpreted in conjunction with features such as duration and intensity to support emotion decoding \cite{hertenstein2009communication}.

Parallel to studies of direct human touch, research on mediated and device-based tactile communication has explored a variety of interfaces, including wearable systems, robotic actuators, and mid-air haptic devices. Yohanan and MacLean introduced the \textit{Haptic Creature}, a social robot that conveys affective states through multimodal tactile behaviours such as ear stiffness, breathing, and purring \cite{yohanan2011design}. Although force-feedback-based emotion communication remains relatively underexplored, early work by Smith and MacLean demonstrated that affective states can be transmitted using haptic feedback alone \cite{smith2007communicating}. Bailenson \textit{et al.} showed that emotions including anger, disgust, joy, fear, sadness, and surprise could be communicated via a haptic device, though recognition accuracy was modest and notably lower than that achieved through direct human handshakes \cite{bailenson2007virtual}. Bonnet \textit{et al.} extended this work by integrating haptic feedback with visual avatars, leading to improved recognition rates for emotions such as anger and disgust \cite{bonnet2011improvement}.

Empirical investigations have also examined the physical characteristics underlying affective touch expression. Huisman \textit{et al.} employed a pressure-sensitive wearable sleeve to analyse how users express emotions through touch, finding that fear, happiness, and anger involved larger contact areas, sympathy was associated with greater applied force, and temporal patterns differed across emotions—for example, anger exhibited shorter intervals between touches than happiness or love \cite{huisman2013towards}. However, this study focused on expression rather than the perceptual decoding of emotions. A more targeted class of wearable systems has since emerged to support interpersonal emotional communication, such as ``hug shirts'' that use distributed air actuators to simulate affective touch remotely \cite{cheok2019huggy}. Ju \textit{et al.} mapped touch-generated sounds to vibration amplitude and asked participants to express four emotions using identical gestures, achieving a recognition rate of 57.74\% compared to a 25\% chance level \cite{ju2021haptic}. Similarly, Bailenson’s earlier work on mediated touch using a 2-DOF force-feedback joystick reported a recognition accuracy of 33.04\% for seven emotions, exceeding the 14.29\% chance level \cite{bailenson2007virtual}.

Importantly, affective touch does not follow a single deterministic encoding scheme \cite{suvilehto2023and}. Substantial inter-individual variability has been reported in how emotions are expressed and perceived through touch, influenced by factors such as personal experience, cultural background, and situational context \cite{gallace2010science}. The importance of individual and contextual differences was further highlighted by Price \textit{et al}. \cite{Price22touch}, who investigated how pairs of people in different types of relationships—such as family members, co-workers, friends, and romantic partners—used simulated distant haptic communication through an haptic glove. Participants employed combinations of pressure, vibration, and thermal feedback to convey and interpret affective meaning, showing that people were able to construct and decode emotional meaning from such signals. Most importantly, however, the study revealed that the range of possible feedback designs was extremely broad and shaped by multiple factors, including familiarity with the other person, the surrounding physical environment of both person, and the nature of the relationship itself.  

From an affective computing perspective, this variability poses a challenge for modelling, as it complicates the construction of representations that are both expressive and generalisable. Besides that, researchers have investigated how touch can be represented in compact, computationally tractable forms. Feature-based representations remain the most common, capturing aspects such as force magnitude, temporal dynamics, spatial extent, and contact duration \cite{gallace2010science} \cite{de2025paving}. These features have been widely used for both recognition and synthesis tasks and offer interpretability grounded in physical interaction.

Within affective computing, tactile signals have been modelled using a range of computational approaches, including feature-based classifiers, probabilistic models, and neural networks \cite{yang2022survey}. These models typically operate on engineered features extracted from pressure, vibration, or force sensors, capturing temporal dynamics, intensity profiles, and spatial patterns \cite{naeini2019novel, ren2024conveying}. Such approaches have enabled the recognition of affective states or touch gestures with moderate to high accuracy in constrained settings.

However, most prior work focuses on recognition rather than generation \cite{ren2024conveying, zhang2025emotion}. When generation is considered, tactile expressions are often produced using predefined mappings or manually designed patterns derived from aggregated human data \cite{ju2021haptic, teyssier2020conveying}. While these methods provide interpretability and control, they implicitly assume that emotional touch can be represented by a limited set of prototypical patterns, potentially overlooking the diversity present in human behaviour.

\subsection{Generative Approaches for Touch and Haptic Feedback}

Beyond recognition and classification for affective touch \cite{zhang2025emotion}, early approaches relied on handcrafted mappings between stimulus parameters—such as vibration intensity, frequency, duration, and spatial activation—and perceptual outcomes derived from psychophysical studies and expert design heuristics \cite{rosenkranz2020mapping}\cite{mathew2005vsmileys}. While such methods provide fine-grained control, they are often inflexible and require substantial manual tuning. More recent work has investigated automated generation of haptic feedback using signal-processing and data-driven techniques, including temporal modulation, envelope shaping, and spatial patterning on vibrotactile arrays and immersive devices \cite{ju2021haptic, smith20203d}. These systems typically map audiovisual content or interaction states to haptic effects and are evaluated in terms of immersion or user experience.

Machine learning–based approaches have further extended this space by learning mappings from affective labels, audio signals, or semantic descriptions to haptic outputs. Some work has explored text-driven generation of tactile sensations, demonstrating that linguistic descriptions can be used to control or synthesize haptic effects \cite{nakayama2024method}. Other approaches combine natural language processing with predefined pattern libraries, selecting or orchestrating tactile stimuli that are emotionally congruent with narrative content \cite{stroinski2025text}. Recent researchers also proposed HapticGen, which was trained on a large audio dataset using an automated audio-to-haptic conversion method. \cite{sung2025hapticgen}.

Although originally developed for text, LLMs have increasingly been adopted as high-level generative or control models in multimodal systems \cite{yin2024survey}. Rather than encoding affective rules explicitly, LLMs learn population-level regularities from large-scale data and can generate outputs that align with common human expectations across domains. In addition, from an affective computing standpoint, LLMs can be understood as powerful generalisation mechanisms \cite{tak2025aware}. Large language models introduce a distinct approach to touch generation. Unlike models trained directly on tactile or sensor data, LLMs operate over high-level semantic descriptions of actions, emotions, and social interactions \cite{ke2025exploring}. Recent work has explored integrating LLMs with touch, haptics, and embodied interaction across generation, control, and interpretation tasks. Prior text-to-touch generation methods use multimodal LLMs to construct object-level tactile descriptions and sensor-level text prompts \cite{tu2025texttoucher}, which are fused within diffusion architectures to generate high-quality tactile signals. Scene-level haptic generation in VR further extends this idea by using LLMs to infer object semantics and physical context and automatically design vibrotactile feedback for entire virtual environments \cite{jingu2025scene2hap}.

LLMs have also been used to unify heterogeneous tactile sensing. UniTouch aligns tactile embeddings with pretrained vision representations and introduces sensor-specific tokens, enabling zero-shot tactile reasoning across tasks such as grasp prediction and tactile question answering \cite{yang2024binding}. In robotic manipulation, language-guided grasp generation frameworks leverage LLMs to map natural-language instructions and point-cloud features into a shared semantic space, enabling unified grasp generation for multiple robotic hands \cite{li2024multi}.

Beyond generation, touch has been explored as an interaction modality for controlling LLMs. Gesture-based text editing systems allow users to manipulate LLM outputs directly via touch gestures (e.g., pinch-to-shorten, spread-to-generate), demonstrating improved usability over conversational interfaces \cite{zindulka2025exploring}. LLMs have also been applied to decoding touch input, where sequence-to-sequence models enable flexible typing from taps, gestures, and hybrid inputs with higher accuracy than traditional decoders \cite{ma2025llm}.

LLM-assisted touch interaction has further been investigated in accessibility contexts, where touch-based interfaces provide alternatives to speech for deaf and hearing-difficulty users interacting with intelligent personal assistants \cite{devries2026deaf}. Finally, LLM-guided interactive editing systems, such as instruction-driven face retouching, show how language can mediate fine-grained, user-in-the-loop multimodal control rather than fully automated processing \cite{xue2025retouchgpt}.

Recent text-to-touch and scene-level haptic generation methods primarily target object- or scene-grounded tactile effects, focusing on synthesizing plausible feedback from semantic and physical context. In contrast, our work generates affective touch data directly from text conditioning, treating touch as a social–emotional signal represented as time-varying tactile measurements. Crucially, we compare generated samples against human-collected touch under the same representation and statistical scale, enabling a direct assessment of whether language-driven signals reproduce the distributional structure, temporal dynamics, and class separability observed in real affective touch, and where they diverge. More broadly, little is known about how LLM-generated tactile signals relate to human touch at the representational level: which tactile features are preserved when touch is generated from language alone, and how these transformations differ across communicative functions such as gesture execution versus emotional expression. By providing a human-anchored evaluation of sensor-level tactile generation, our approach moves beyond subjective criteria such as realism or usability and offers a controllable route to expanding affective touch datasets while remaining grounded in human tactile behaviour.

\section{Materials \& Methods} \label{3_Materials}

To validate an LLM’s ability to generate tactile signals that carry interpretable affective and gestural meaning, we collect behavioural data on how people perceive and decode these stimuli. Participants are tasked with decoding 10 emotions (anger, fear, disgust, happiness, surprise, sadness, confusion, comfort, calm, and attention) and 6 touch gestures (hold, pat, tickle, rub, tap, and poke) conveyed through the vibrotactile device. One generated stimulus per emotion and per gesture was selected and presented consistently to all participants. Each stimulus is delivered as a 25×T multichannel time series, where the 25 channels correspond to the 5×5 motor grid and each channel specifies the time-varying vibration intensity over the stimulus duration. Prior to data collection, participants completed a short familiarisation phase in which we provided written definitions of all emotion and gesture labels (to reduce ambiguity and ensure consistent interpretations, particularly for non-native English-speaking participants) and confirmed that the provided category meanings were understood. During the experiment, participants experienced each tactile stimulus individually and rated their perceived affect using the Self-Assessment Manikin (SAM) \cite{bradley1994measuring} along the dimensions of arousal and valence. Ratings were provided on a 9-point scale ranging from 1 to 9 \cite{tsonos2008methodology}. To capture both dimensional perception and categorical decoding, participants then performed a forced-choice classification task, selecting the single emotion or gesture label that best matched the stimulus. Stimuli were presented in a fully randomized and counter-balanced order across participants to mitigate sequence and learning effects, and short breaks were provided to reduce fatigue. The following sections describe the experimental apparatus, procedure, and data acquisition in detail.

\begin{figure}
    \centering
    \includegraphics[width=\linewidth]{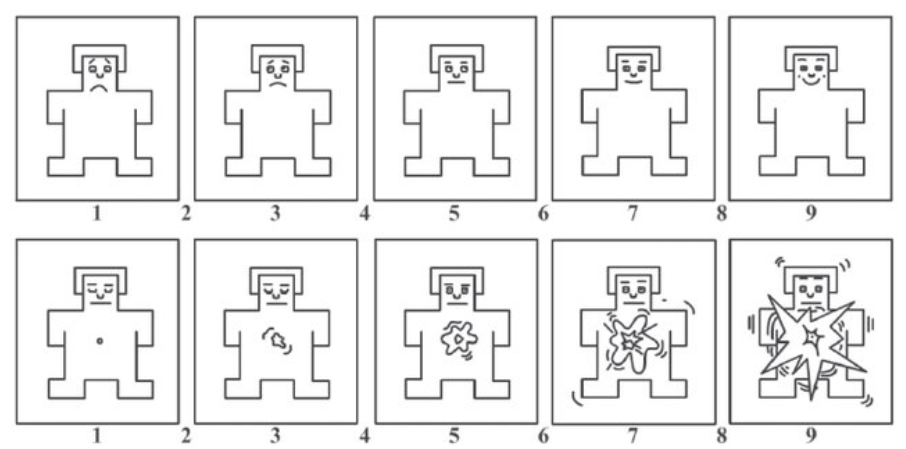}
    \caption{SAM for valence and arousal, the first row is valence, and the second row is arousal.}
    \label{fig:sam}
\end{figure}

\label{sec2:Materials}

\subsection{Equipment}

\subsubsection{Vibration sleeve design}


Following Ren \textit{et al.}'s design, we adopt a similar spatial structure of tactile stimulation \cite{ren2024conveying}. Instead of embedding the actuators in a robotic receptionist platform, we implemented a wearable vibrotactile sleeve that preserves the same arrangement of touch pixels, enabling comparable spatial tactile patterns to be delivered on the arm. The vibrotactile device consists of a 5×5 array (25 channels) of coin-type vibration motors integrated into an upper-arm sleeve, such that each actuator makes direct contact with the skin to deliver localized tactile cues. The array is powered by a 3.3 V supply and controlled by a single Raspberry Pi, with each motor switched by a BC557B PNP transistor acting as a high-side switch (Fig.~\ref{fig:motors1}). The use of transistors is necessary because the Raspberry Pi GPIO pins are designed for logic-level signaling and cannot safely deliver the current required to drive vibration motors directly; powering motors from GPIO would risk voltage droop, unstable actuation, overheating, and potential damage to the controller. Instead, the GPIO pins provide only a low-current control signal to the transistor, while the motor current is drawn from the external supply through the switching stage, ensuring both electrical protection and stable actuation across all 25 channels.

Vibration intensity is controlled using pulse-width modulation (PWM) generated at a carrier frequency of 45 Hz. The PWM signal rapidly toggles each transistor between on/off states while varying the duty cycle, i.e., the proportion of time the motor is energized within each cycle. Adjusting duty cycle changes the effective power delivered to the motor and therefore the perceived vibration strength without altering the supply voltage. For each stimulus, we stream a 25×T intensity matrix to the controller, where each of the 25 channels corresponds to one motor in the grid and each column represents the desired intensity at a discrete time step. This matrix is rendered on the sleeve by updating the per-motor PWM duty cycle over time, producing coordinated spatiotemporal vibration patterns across the 5×5 array. Operating at 45 Hz provides a consistent temporal update rate for all channels and enables fine-grained amplitude modulation, supporting a wide dynamic range of spatial and temporal patterns, including localized emphasis, graded intensity profiles, and time-varying sequences over the full actuator grid.

\subsubsection{Model selection rationale.}
In this study, LLMs act as population-level semantic compressors of affective meaning, rather than motor models. Specifically, we used GPT-4o \cite{hurst2024gpt}as the generative model for affective touch representations. This choice was motivated by GPT-4o’s balance between semantic expressiveness, multimodal reasoning capacity, and response stability \cite{murad2024unveiling}. Compared to earlier models (e.g., GPT-3.5), GPT-4o demonstrates substantially improved sensitivity to nuanced social and emotional language, which is critical for mapping high-level affective descriptions to structured tactile patterns. Compared to earlier GPT-4 variants and newer frontier models, GPT-4o offers greater output consistency under controlled prompting, reducing stochastic variability that could otherwise confound feature-level comparisons with human data. Importantly, GPT-4o was selected not to maximise raw generative power, but to provide a stable, reproducible, and interpretable baseline for studying how large language models internalise generalisable affective-touch patterns. The goal of this work is not to benchmark the latest frontier model, but to establish a reproducible baseline for analysing how large language models encode and transform affective touch representations. Newer models released after data collection (e.g., GPT-5) therefore fall outside the scope of this study and are left for future work as they continue to exhibit human-like affect discrimination performances \cite{narimatsu2025emotion}.

\subsubsection{Prompt Engineering}\label{sec_prompt}

\begin{figure}[h]
\centering
    \centering
    \includegraphics[width=\columnwidth]{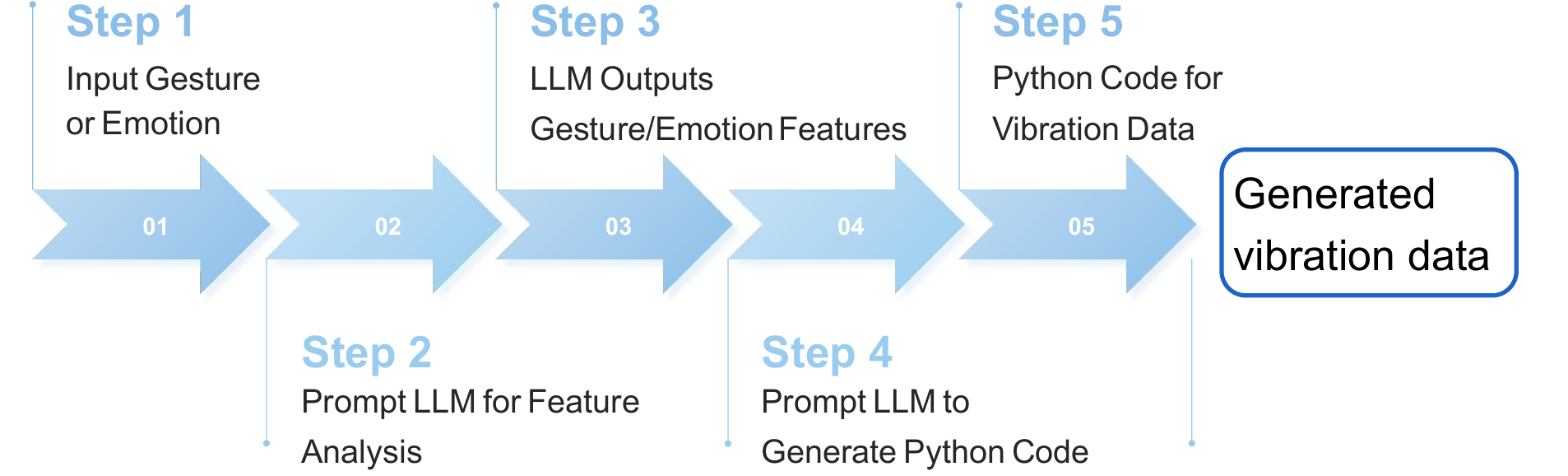}
\caption{Workflow of LLM-generated pressure data synthesis for subsequent vibration-based tactile rendering.}
    \label{fig:Flow_chart}
\end{figure}

In developing an LLM-based pipeline for vibrotactile data generation, we iteratively tested several prompting strategies. Our initial approach asked the model to directly output a full 10-second dataframe (CSV table) given only an emotion or gesture label. In practice, this was constrained by output token limits and produced results that were often incomplete, poorly formatted, or misaligned with the requirements of our task (e.g., smooth temporal evolution, spatial coherence across the 5×5 grid, and patterns that can be executed reliably on the motor array). Beyond direct table generation, we also explored few-shot imitation (providing one or two example sequences), single-shot ``analysis-to-data'' prompting (requesting interpretation and full data in one response), and self-refinement loops (generate–critique–revise). However, these alternatives were similarly unreliable: they tended to overfit surface formatting, were vulnerable to truncation, or failed to consistently satisfy temporal smoothness and execution constraints across all timesteps. We therefore shifted from ``direct data dumping'' to a program-aided, multi-step prompting workflow, where the model first reasons about the expected spatiotemporal characteristics of the target emotion or gesture and then generates executable code to instantiate the full sequence under explicit constraints. This change improves controllability and reproducibility, and it lets us generate data under the same duration and array configuration as in the human dataset, enabling a fair comparison.

\paragraph{Prompt:}
As shown in Algorithm~\ref{alg:llm_tactile_generation}, the synthetic tactile data generation process follows a two-stage LLM-based pipeline to generate vibrotactile time series that are both executable and comparable to human recordings. First, we applied chain prompting to separate high-level interpretation from low-level synthesis: the LLM was prompted to articulate the expected spatiotemporal features of a target emotion/gesture on a 5×5 grid (e.g., where activity should concentrate, how intensity should evolve, and what temporal dynamics are characteristic). Second, we decomposed the task by converting this feature-level description into a constrained generation step, where the model produced executable Python code rather than directly outputting the full 10-second matrix. This program-aided strategy mitigates token limit truncation and enforces a deterministic output structure (dataframe, CSV format), while allowing explicit constraints to be encoded (smooth transitions, natural onset, and sustained changes over multiple timesteps). Finally, we grounded generation in the same measurement frame as the human dataset by instructing the model to output sensor-level data under matched duration and array configuration, enabling direct comparison using an identical preprocessing pipeline and evaluation metrics.

Specifically, this approach uses a chain of prompts to guide an LLM (\textit{gpt-4o}) to generate vibration data for a 5x5 grid of vibration motors. Inspired by previous work where 10-second data was collected from humans and transformed into vibration patterns to convey emotions \cite{ju2021haptic}, we asked the LLM to generate 10 seconds of vibration data. The vibration data generation flow chart is shown in Fig.~\ref{fig:Flow_chart}. The process begins by prompting the LLM to analyze the features of a specific gesture or emotion (e.g., happiness, sadness, rub, tap). The LLM is prompted to describe how an emotion or gesture would manifest as a pressure distribution over a spatial grid, which is then mapped to vibrotactile signals by modulating vibration magnitude across motors and time. This design assumes that pressure can serve as an intermediate representation, as it provides a more intuitive and structured description of touch interactions compared to direct vibration parameters. Such a representation aligns more closely with how humans conceptualize physical contact, which in turn facilitates more coherent and interpretable pattern generation by the LLM. However, pressure and vibration are not equivalent modalities. Pressure captures force magnitude, contact area, and interaction dynamics (e.g., poking or rubbing), whereas vibration primarily conveys temporal variations in amplitude and frequency. As a result, mapping pressure-derived patterns to vibration inevitably leads to information loss, particularly in terms of absolute force and movement characteristics. Despite this limitation, pressure provides an intuitive and structured representation for eliciting spatial–temporal patterns from the LLM, which can then be consistently translated into vibration. This trade-off enables controllable stimulus generation while acknowledging reduced signal fidelity.

The prompt also directs the model to account for smooth transitions in pressure values, reflecting the natural progression of touch or emotional cues. This ensures a natural onset and decay of the motors. Once the analysis is complete, a second prompt uses the insights from the first to generate Python code. This code simulates the vibration data by creating a data frame, capturing the evolving vibration patterns over time. The Python code ensures that the data is in a format that can be used directly to control the 5x5 grid of vibration motors. Key requirements like smooth pressure transitions and sustained changes over multiple time steps are emphasized to ensure the data is suitable for producing realistic haptic feedback. The output of this process is a CSV file for 10 seconds of vibration data. The motor distributions and examples of visualization of LLM-generated data are shown in Fig.~\ref{fig:motors1},  Fig.~\ref{fig:anger}, and Fig.~\ref{fig:rub}. The detailed prompts, code, and visualization can be found in our GitHub repos\footnote{\url{https://github.com/TouchedByLLM/LLM_generate_data}}. To enable a fair comparison between human-generated and LLM-generated data, we prompted the LLM to generate sensor-level tactile data under the same conditions as the human participants. The resulting LLM-generated data were then analysed and compared directly with the human data using the same processing pipeline and evaluation metrics.

\begin{algorithm}[t]
\caption{Two-Stage LLM-Based Synthetic Tactile Data Generation}
\label{alg:llm_tactile_generation}
\begin{algorithmic}[1]

\Require Label set $\mathcal{C} = \{c_1, c_2, \dots, c_n\}$ (gestures or emotions)
\Require Sensor grid size $G = 5 \times 5$
\Require Sampling frequency $f = 45$ Hz
\Require Recording duration $T = 10$ s
\Require Pressure range $P = [0,255]$

\Ensure Synthetic tactile dataset $\mathcal{D}$

\State Initialize empty dataset $\mathcal{D}$

\For{each label $c \in \mathcal{C}$}

    \State \textbf{Stage 1: Feature reasoning}

    \State Construct feature prompt $\mathcal{P}_{feature}(c)$ containing:
    \Statex \hspace{1em} target label $c$
    \Statex \hspace{1em} sensor grid structure $(5 \times 5)$
    \Statex \hspace{1em} temporal setting $(45$ Hz, $10$ s$)$
    \Statex \hspace{1em} constraints on:
    \Statex \hspace{2em} temporal pressure evolution
    \Statex \hspace{2em} spatial pressure distribution
    \Statex \hspace{2em} motion dynamics

    \State Query LLM with $\mathcal{P}_{feature}(c)$
    \State Receive tactile behaviour description $\mathcal{F}(c)$

    \State \textbf{Stage 2: Code synthesis}

    \State Construct code prompt $\mathcal{P}_{code}(c,\mathcal{F}(c))$ containing:
    \Statex \hspace{1em} tactile behaviour description $\mathcal{F}(c)$
    \Statex \hspace{1em} generation constraints:
    \Statex \hspace{2em} 450 time steps
    \Statex \hspace{2em} 25 tactile channels
    \Statex \hspace{2em} integer pressure values in $[0,255]$
    \Statex \hspace{2em} temporal smoothness
    \Statex \hspace{2em} neighbouring spatial consistency
    \Statex \hspace{2em} sustained pressure transitions
    \Statex \hspace{2em} CSV output format

    \State Query LLM with $\mathcal{P}_{code}(c,\mathcal{F}(c))$
    \State Receive executable Python code $\mathcal{S}(c)$

    \State Execute $\mathcal{S}(c)$ to generate tactile sequence $\mathcal{X}(c)$

    \State Save $\mathcal{X}(c)$ as CSV file

    \State Add $\mathcal{X}(c)$ to $\mathcal{D}$

\EndFor

\State \Return $\mathcal{D}$

\end{algorithmic}
\end{algorithm}

\subsection{LLM-generated datasets}
\label{sec:LLM_generated_dataset}

For each emotion and touch gesture, we generated five data samples. To derive a single representative sample according to the section.~\ref{sec_prompt}, we adopted a consensus-based selection strategy. Specifically, we computed pairwise distances among the five samples in a feature space capturing their key temporal and spatial characteristics. The sample with the smallest average distance to the other four—corresponding to the medoid, was selected as the representative stimulus, as shown in the Fig.~\ref{fig:happiness}, Fig.~\ref{fig:anger}, Fig.~\ref{fig:rub} and Fig.~\ref{fig:poke}, and only the representative stimulus was selected and used per emotion and per touch gesture in the experiment. This procedure favours the most central and stable instance across repeated generations, reducing sensitivity to stochastic variability while avoiding reliance on extreme or idiosyncratic samples. The generated values represent pressure and are mapped directly to vibration magnitude, as indicated in the prompt. As specified in the instructions, these values are used to control the vibration motors. This design choice was made to maintain consistency with Study 2, where tactile data were collected using pressure sensors. Accordingly, pressure values are translated into vibration magnitude for stimulus generation.

\subsubsection{Case study of generated data}

Below, we report the output of the first prompt and provide a visualization of the second output on GitHub. To illustrate how the LLM generates sensor-level tactile data across different affective and action-oriented conditions, we present four representative cases covering both emotional expressions (anger and happiness) and touch gestures (rub and hold). These cases were selected to span a range of interaction dynamics, from highly dynamic and irregular patterns (anger) to light and rhythmic contact (happiness), repetitive motion with spatial gradients (rub), and short, discrete contact events (poke). Together, they demonstrate how the LLM translates high-level semantic descriptions into distinct spatiotemporal pressure patterns at the sensor level, reflecting differences in intensity, temporal structure, spatial distribution, and variability across conditions.

\begin{figure*}[h]
    \centering
        \includegraphics [width=\textwidth]{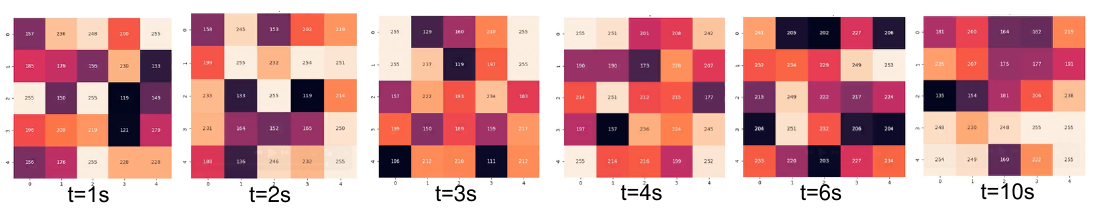}
    \caption{Illustration of successive frames of an LLM-generated \textit{anger} emotion, showing irregular, high-intensity, and rapidly fluctuating spatiotemporal activation across the grid.}
    \label{fig:anger}
\end{figure*}

\textbf{Case 1: Anger.} \textit{Anger: A strong feeling of annoyance, displeasure, or hostility. 1. The sensor readings should show intense, erratic fluctuations across the 5x5 grid, representing the motion of anger. Anger is often expressed in strong, drastic movements, which should be reflected in the pressure readings over time. 2. The sensor values may not vary smoothly across neighboring sensors due to the chaotic, uncontrolled nature of anger. Given its chaotic pattern, the readings' spatial variation may be random, and their temporal variation may display sudden, sharp increases and decreases. 3. Ensure that the pressure alternates between high and low rapidly and unpredictably, reflecting the turbulent nature of anger. This gesture might entail slamming or striking, followed by complete release; therefore, pressure could peak at certain moments, going back to yielding very low or no pressure reading on certain sensors.}The visualisation can be seen in Fig.~\ref{fig:anger}.

\begin{figure*}[h]
    \centering
        \includegraphics [width=\textwidth]{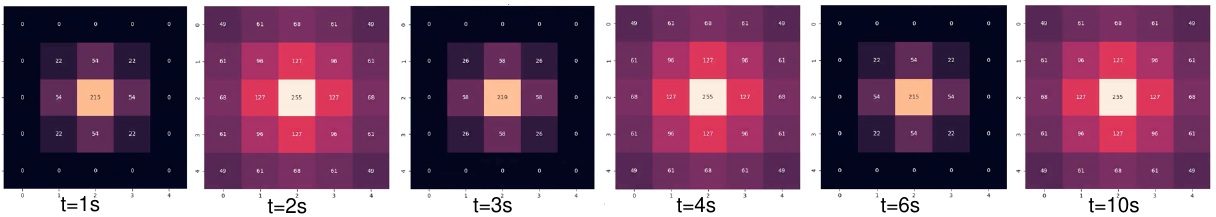}
    \caption{Illustration of successive frames of an LLM-generated \textit{happiness} emotion, exhibiting a rhythmic, heartbeat-like temporal pattern.}
    \label{fig:happiness}
\end{figure*}

\textbf{Case 2: Happiness.} \textit{Happiness: Feeling or showing pleasure or contentment. 1. The sensor readings should display a dynamic, light and rhythmic pattern across the 5x5 grid. This might resemble a gentle touch gesture, so the pressure would start light, increase slightly and then decrease, showing a person lightly touching and then lifting their hand away. 2. Each touch would likely involve multiple sensors, but perhaps not all of them at once. Across neighboring sensors, the variation of pressure should demonstrate slight spatial/temporal fluctuation. The tap sequence will affect more central sensors and then, with decreasing intensity, the outer ones. Thus, this gesture should recreate sort of a ripple effect. 3. This gesture could also be associated with variability and randomness. A happy person might not move their hands exactly evenly or repetitively, so the gesture should reflect that with some variation in which sensors detect pressure and how strong it is. This could be shown through sporadic increases and decreases in pressure values on different parts of the grid at different times, effectively creating varying ``hotspot'' throughout the gesture. 4. Over time, the overall pressure would likely stay the same because the hand is not pressing harder just because the individual is happy. Instead, the pressure would alternate with brief periods of stasis where the hand is away from the sensor grid. Therefore, we might see more rapid changes in the temporal analysis. 5. Furthermore, as this is more like a celebratory gesture, the overall motion will not be confined to a specific section of the sensor but mostly cover the full grid. The upper side of the grid might show less frequent contact than its central and lower parts due to the natural hand position during such kind of celebratory tap. All in all, the Happy: Feeling or showing pleasure or contentment. would create sporadic yet rhythmic pressure readings across the 5x5 grid of sensors.} As shown in Fig.~\ref{fig:happiness}.

\begin{figure*}[h]
    \centering
        \includegraphics [width=\textwidth]{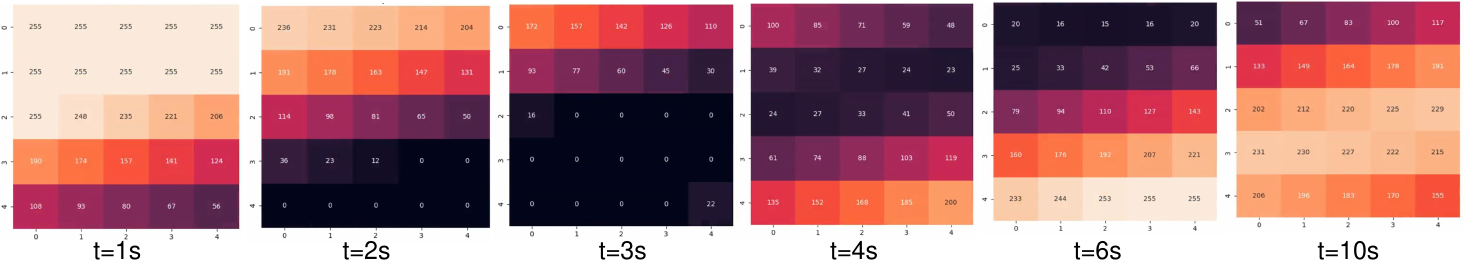}
    \caption{Illustration of successive frames of an LLM-generated \textit{rub} gesture, revealing a coherent wave-like spatiotemporal activation pattern.}
    \label{fig:rub}
\end{figure*}

\textbf{Case 3: Rub.} \textit{For the Rub gesture: 1. The sensor readings should illustrate a consistent, oscillating pattern across the 5x5 grid due to the repetitive back-and-forth motion of the rub. The readings should show the path of the motion across the grid. 2. The pressure would generally be more intense in the center of the grid (where the main contact occurs) and softer on the edges due to the pressure being most applied in the center during the rub. Although this could vary depending on where the rub starts and finishes. The pressure values should demonstrate a gradient, transitioning from high to low on both sides of the rubbing path. 3. As the rub is a firm and stubborn gesture, the readings should show a fast increase and decrease of pressure in specific areas corresponding to the rub path. When the rub motion is at its highest intensity, the sensors it directly passes over will peak, whereas the neighboring sensors will have lower readings. As the rub continues, the readings will shift with the motion, creating a wave-like pattern. 4. The gesture is repetitive, so you will see cyclical patterns in the data as the rub moves back and forth across the grid. The back-and-forth motion will cause the pressure to increase and decrease repeatedly on the same set of sensors, thereby creating cyclical time-series data. 5. Notably, as this is a physical gesture, there should be some noise in the data to replicate small natural hand movement variations, imperfections in the rub path, or pressure variations caused by muscle fatigue over the 10 seconds of rubbing. The randomness of these factors is necessary to make the data realistic.} Which can be seen in Fig.~\ref{fig:rub}.

\begin{figure*}[h]
    \centering
        \includegraphics [width=\textwidth]{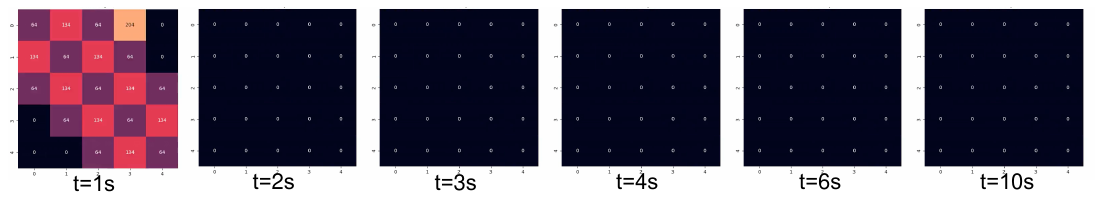}
    \caption{Illustration of successive frames of an LLM-generated \textit{poke} emotion, showing localized, transient spikes of activation with rapid onset and decay.}
    \label{fig:poke}
\end{figure*}

\textbf{Case 4: Poke.} \textit{For the ``Poke'' gesture: 1. Temporal Pressure Evolution: The pressure readings for a ``poke'' gesture should exhibit a quick rise to a peak followed by a rapid decline to baseline. This sequence should resemble a spike in each affected sensor's data. Specifically, the pressure will rapidly increase at the moment of initial contact, reach a peak, and then diminish as the finger is withdrawn or pressure is relieved. 2. Spatial Pressure Variation: The ``poke" will affect a localized area on the grid. The sensor directly beneath the point of contact will show the highest pressure value, while surrounding sensors will experience a gradient of decreased pressure. The peak pressure should be concentrated on a single sensor or a very small cluster of sensors, with pressure diminishing sharply across neighbouring sensors. 3. Motion Type in Sensor Readings: This gesture would create readings that are sudden and isolated compared to other gestures that involve wider movement. The data would show a clear, isolated spike in the sensors directly beneath and slightly surrounding the point of contact. The pressure increases sharply as the poke is applied and decreases just as sharply once the pressure is released. Overall, this pattern will produce a distinct, singular peak in the affected sensors' time-series data, clearly demarcating the moment the poke occurred.} As visualised in Fig.~\ref{fig:poke}.

\section{Study 1: Emotion Decoding from LLM-Generated Touch}\label{4_emotion}

\subsection{Participants}

We recruited 32 participants from a university campus population (17 self-identified as female and 15 as male; mean age $27.5 \pm 3.6$ years). All participants reported normal tactile sensation and no known neurological or skin conditions that could affect vibrotactile perception. Participation was voluntary and they received 10 euros as compensation for their time. The study procedures complied with the ethics regulations of \emph{ANONYMOUS}, and all participants provided informed consent prior to the experiment. 

\subsection{Experiment setup}

To explore emotion decoding via touch-based expression, we conducted a controlled laboratory experiment (Fig.~\ref{fig:interaction}) in which participants perceived vibrotactile stimuli generated by the LLM and reported their interpretations. The experiment comprised two sessions. In Session~1, participants \textit{decoded emotions conveyed by the robot} through the vibrotactile sleeve. In Session~2, participants decoded tactile gestures conveyed by the robot. Participants wore the vibrotactile sleeve on their left upper arm with direct contact to bare skin (i.e., no clothing between the sleeve and the arm) to ensure consistent vibration transmission and minimise attenuation across participants. All participants were right-handed; accordingly, the sleeve was placed on the left upper arm to keep the dominant hand free for laptop-based responses (e.g., selecting the perceived category and rating perceived affect such as arousal and valence). This placement minimised interference between stimulus delivery and response input and ensured stable contact between the actuator array and the skin across trials.

\begin{enumerate}

    \item \textit{Pre-session:} Participants were fitted with the vibration device and their perception threshold was set. 
       
    \item \textit{Decoding Emotions from the Robot:} Participants were asked to interpret emotions from 10 stimuli delivered by the robot through the wearable device. For each stimulus, they rated arousal and valence and identified the specific emotion. Each stimulus lasted 10 seconds, with time provided between stimuli for participants to provide their responses. The next stimulus was offered once participants indicated they were ready. 
    
    \item \textit{Decoding Tactile Gestures from the Robot:} In this session, participants decoded touch gestures from 6 stimuli delivered by the robot through the wearable device. For each stimulus, they identified the corresponding gesture and could replay it as needed until they were sure of their answer. Each stimulus lasted 10 seconds, with preparation time given between stimuli. As before, the next stimulus was offered when participants indicated they were ready.

\end{enumerate}

\section{Decoding results and analysis}\label{5_CM}

\subsection{Emotion decoding}

\begin{figure}[b]
\centering
    \centering
    \includegraphics[height=8cm]{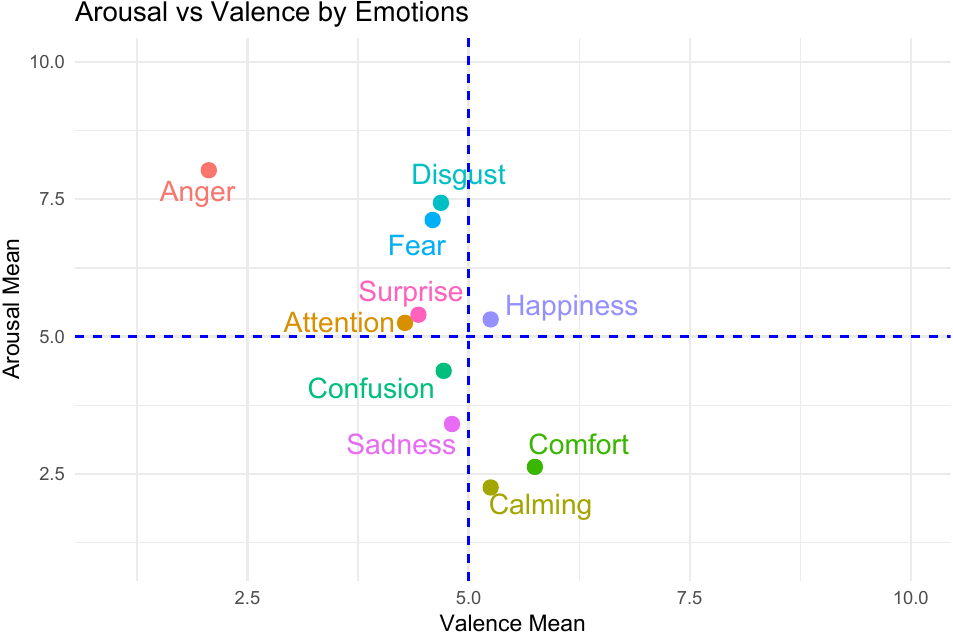}
\caption{Arousal and valence rating distribution of emotions.}
    \label{fig:emotion_va}
\end{figure}

We averaged participants' arousal and valence ratings for different emotional stimuli, which are shown in Table~\ref{tab:emotion_va}. Figure~\ref{fig:emotion_va} illustrates the distribution of the 10 emotions within the emotion complex model. Participants on average placed \textit{happiness} in the high-arousal, positive-valence quadrant. \textit{Disgust}, \textit{fear}, \textit{surprise} and \textit{anger} were placed in the high-arousal, negative-valence quadrant. \textit{Confusion} and \textit{sadness} were assigned to the low-arousal, negative-valence quadrant, while \textit{comfort} and \textit{calming} were grouped in the low-arousal, positive-valence quadrant. This classification is consistent with the emotion categorisation described in Russell's complex model and previous studies~\cite{noordewier2013valence, bradley2001emotion}. However, despite this apparent consistency with previous emotion classification results, it is important to note that the average arousal ratings for happiness (5.3), surprise (5.3), and confusion (4.4) are only slightly shifted from the midpoint of the scale. This indicates that although participants tended to classify these emotions as belonging to the high-arousal or low-arousal category, their perceived arousal levels were in fact only marginally higher or lower than neutral. This pattern may reflect intensity modulation rather than misclassification. In dimensional emotion models such as the Geneva Emotion Wheel \cite{sacharin2012geneva} and Plutchik's framework \cite{plutchik1965emotion}, proximity to the centre corresponds to lower emotional intensity. Given the limited expressivity of vibrotactile signals, the generated stimuli may encode emotions with reduced intensity, resulting in ratings that cluster around the midpoint. This is particularly plausible for affective states that rely on sustained or nuanced physical cues, which are difficult to reproduce through vibration. In addition, in the absence of contextual or situational cues, certain emotions may be harder to express with strong arousal, leading to more moderate ratings. Finally, the prompt design did not explicitly enforce highly exaggerated or extreme emotional expressions, which may have further contributed to the moderate intensity of the generated stimuli.

\begin{table*}[t]\footnotesize
\setlength{\abovecaptionskip}{0.0cm}   
	\setlength{\belowcaptionskip}{0.0cm}  
	\renewcommand\tabcolsep{2.0pt} 
	\centering
	\caption{Arousal and valence of different emotions and decoding accuracy (\%)}
	\begin{tabular}
	{
	p{1.4cm}<{\centering} 
 p{1cm}<{\centering} 
	 p{1.4cm}<{\centering} 
  p{1.4cm}<{\centering}
	p{1cm}<{\centering}
 	p{1.4cm}<{\centering}
        p{1cm}<{\centering}
 	p{1.4cm}<{\centering}
 	p{1.4cm}<{\centering}
 	p{1.4cm}<{\centering}
 	p{1cm}<{\centering}
	} 
\hline

     {Emotions} & {Happiness} & {Surprise}  & {Fear} & {Disgust} & {Anger} & {Comfort}  & {Attention} & {Calming} & {Confusion} & {Sadness} \\

\hline
   {Arousal} & {$5.3\pm2.0$} & {$5.3\pm2.2$} & {$7.1\pm1.9$} & {$7.4\pm1.7$} & {$8.0\pm1.5$} & {$2.6\pm1.9$} & {$5.3\pm1.9$} & {$2.3\pm1.9$} & {$4.4\pm2.1$} & {$3.4\pm2.1$}\\
   {Valence} & {$5.3\pm2.3$} & {$4.4\pm1.9$} & {$4.6\pm2.8$} & {$4.7\pm2.5$} & {$2.1\pm1.4$} & {$5.8\pm1.5$} & {$4.3\pm1.8$} & {$5.3\pm2.0$} & {$4.7\pm2.3$} & {$4.8\pm2.2$}\\
    {Accuracy} & {$21.9$} & {$\textbf{25.0}$} & {$\textbf{31.2}$} & {$21.9$} & {$\textbf{68.8}$} & {$\textbf{25.0}$} & {$\textbf{31.2}$} & {$\textbf{37.5}$} & {$12.5$} & {$28.1$}\\
    {Sig.(p)} & {$0.06$} & {$0.03$} & {$<0.01$} & {$0.06$} & {$<0.01$} & {$0.03$} & {$<0.01$} & {$<0.01$} & {$0.42$} & {$0.28$}\\

     \hline

    \end{tabular}
\label{tab:emotion_va}
\end{table*}





\begin{figure*}[h]
\centering
    \includegraphics[height=6cm]{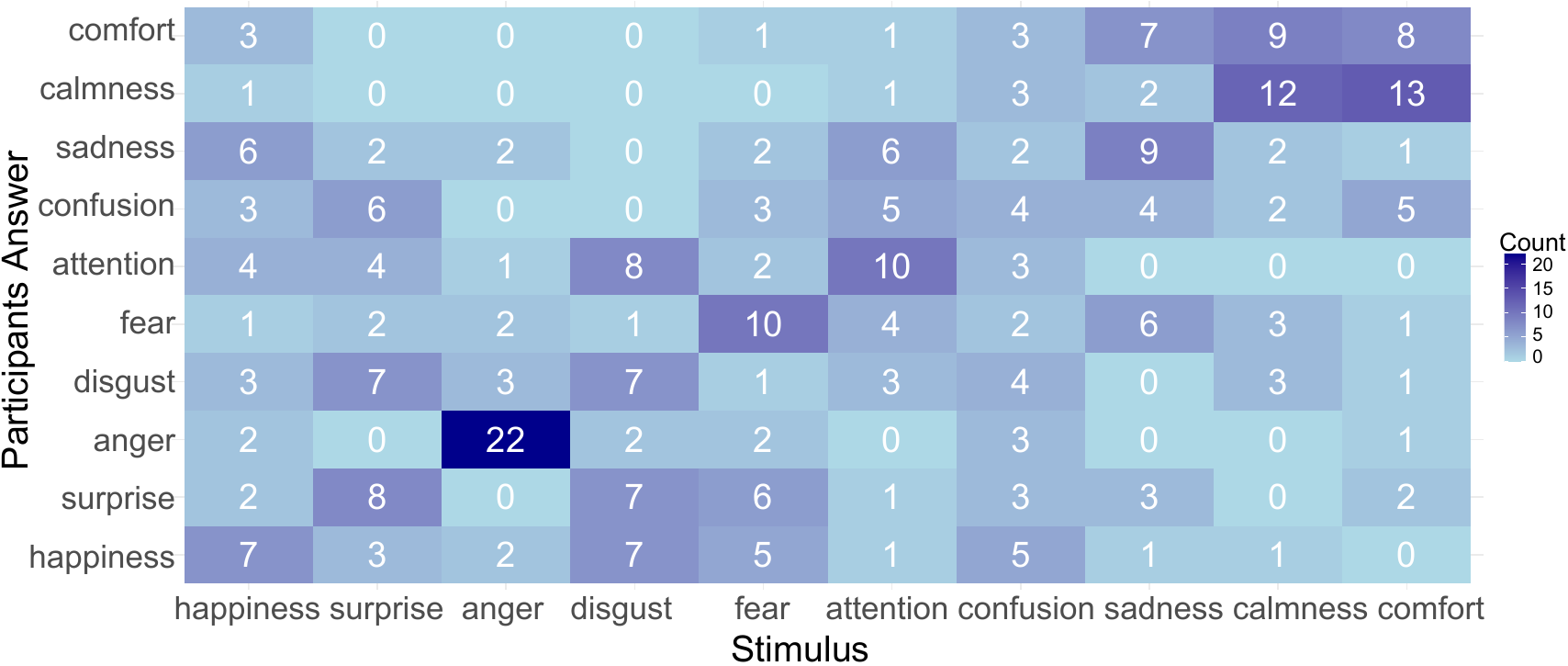}
    \caption{Confusion matrix for emotions}
    \label{fig:emotion_confusion}
\end{figure*}

The classification results in Fig.~\ref{fig:emotion_confusion} showed that 22 out of 32 participants were correctly classified as the \textit{anger} stimuli, making it the most accurately decoded emotion. This was followed by \textit{comfort}, which 13 participants decoded correctly, and \textit{calming}, decoded correctly by 12 participants. The overall decoding accuracy across the 10 emotions is 30.3\%. Previous research \cite{nummenmaa2014bodily} compared participant responses to the probability of randomly guessing correctly (the ``chance level''). In our experiment, the chance level for emotions is 10\%. Previous research \cite{thompson2011effect, hertenstein2006touch} explored emotion decoding among couples and strangers, and the results we obtained in our research are similar to the results they presented for strangers (37.5\%).  And Table~\ref{tab:emotion_va} presents the decoding accuracy for each emotion, along with its statistical significance level, in comparison to the chance level. In addition, compared to a chance level of 10\%, the participants' decoding results (30.3\%) are significantly above chance ($t(31) = 7.89, p<0.001$). Therefore, we can conclude that the participants succeeded in decoding the emotional data generated by the LLM, and the LLM has the ability to generate affective touch.

\subsection{Confusion Matrix Analysis for Emotion}
As for emotion decoding accuracy, the confusion matrix shows a clearly non-uniform and asymmetric pattern, suggesting that misclassifications are not evenly distributed across categories. This structure can be interpreted in two, not mutually exclusive, ways. First, it may reflect properties of the generated stimuli, the model may encode some emotions with more distinctive tactile signatures than others, leading to systematic confusions for categories whose cues are weaker or overlapping. Second, it may reflect human perceptual limits and semantic ambiguity in affective touch, some emotions are inherently harder to convey or distinguish through vibration alone, and participants may therefore rely on coarse affective dimensions (e.g., arousal/valence) rather than discrete labels, producing predictable confusions between conceptually adjacent emotions. In this sense, the observed asymmetries likely arise from an interaction between the model’s encoding strategy and the intrinsic ambiguity of touch-based emotion perception.

Anger shows the clearest categorical distinctiveness in the confusion matrix, with a pronounced diagonal peak (22 correct responses) and minimal spillover. This pattern suggests that the LLM encodes anger with a stable tactile “signature” that participants can reliably recognise, likely driven by salient physical cues such as higher intensity, sharper onsets, or more abrupt temporal dynamics. In contrast, calmness and comfort exhibit weak diagonal dominance and broad dispersion across adjacent categories: calmness is most often misclassified as comfort (9), while comfort is frequently confused with calmness (13) and confusion (5). Sadness occupies an intermediate position, while it receives some correct classifications, it is frequently confused with comfort (7), fear (6), and confusion (4). This dispersion suggests that the LLM does not encode sadness as a distinct tactile pattern, but rather as a moderately low-intensity, ambiguous signal that overlaps with both negative and neutral affective states. Rather than indicating purely model failure, this clustering is consistent with prior affective-touch findings that emotions occupying nearby positions in valence–arousal space tend to be perceptually confusable, especially for low-arousal states. Participants tended to decode low-arousal positive states similarly, suggesting that these generated patterns collapse into a shared tactile region for participants. This pattern reflects a known limitation of touch-based emotion decoding: fine-grained distinctions within the same affective neighbourhood are difficult to convey without additional contextual or multimodal information, a challenge that also appears in LLM-generated patterns and study on human-human haptic mediated communication \cite{Price22touch}.


In addition, \textit{confusion} exhibits broad cross-classification with across \textit{surprise}, \textit{attention}, \textit{sadness}, and \textit{fear}, with no strong diagonal value dominance. This pattern reflects the inherently abstract nature of confusion as an emotional concept, which lacks a clear physical correlate and is therefore difficult to translate into a distinct tactile form. \textit{Attention} shows a more structured but still asymmetric pattern. While it has a noticeable diagonal value (10), it is frequently misclassified as \textit{sadness} (6) and misclassified with \textit{confusion} (5) and \textit{fear} (4). This suggests that the LLM associates attention with elevated activity or alertness, but does not clearly separate it from other high-engagement or high-arousal states. Fear displays substantial overlap with \textit{surprise} (6) and \textit{happiness} (5), indicating that the model encodes fear primarily through heightened intensity rather than through threat-specific tactile cues.

Finally, participants struggled to decode \textit{surprise}, \textit{disgust}, \textit{confusion}, and \textit{happiness}, suggesting that the LLM does not produce strongly separable tactile signatures for these categories. \textit{Surprise} is most often interpreted as \textit{disgust} (7) or \textit{confusion} (6), implying that its cues are not consistently perceived as positive or negative valence but rather as an ambiguous, high-uncertainty sensation that overlaps with aversive or uncertain states. \textit{Happiness} is frequently confused with \textit{attention} (4) and \textit{sadness} (5). A plausible explanation is that the LLM expresses happiness primarily through rhythmic, repeating modulation, rather than through intensity contrast or a distinctive spatial pattern. Rhythm is a salient cue for engagement, which can bias interpretations toward attention; conversely, when the rhythm is slower, lower-amplitude, or more uniform, it may be perceived as soothing or monotonous, shifting judgments toward sadness. Overall, these results indicate that the current mapping relies on tactile features (e.g., temporal regularity) that are perceptually strong but not uniquely diagnostic for discrete emotions, leading to systematic overlap with neighbouring affective categories.

Taken together, the confusion matrix suggests that decoding performance is shaped less by “category correctness” than by the inherent ambiguity of affective touch and of emotional labels themselves. Touch provides a low-bandwidth, context-dependent channel, and several target emotions—especially low-arousal positive states or cognitively defined categories—may simply lack a stable, distinctive tactile form that can be recognised consistently across participants. As a result, the LLM’s outputs appear to organise emotions into overlapping regions rather than sharply separated classes: participants succeed when an emotion can be anchored to salient physical cues (e.g., intensity, abruptness, strong temporal contrast), but confusion rises when the intended meaning depends on subtler qualities or interpretation. In this sense, the observed clustering likely reflects a joint limitation of (i) the fuzziness of emotion categories, (ii) the perceptual ambiguity of tactile communication, and (iii) the fact that some emotions are intrinsically harder to express through touch without additional contextual or multimodal support.






\begin{table}[h]
\footnotesize
\setlength{\abovecaptionskip}{0.0cm}   
	\setlength{\belowcaptionskip}{0.0cm}  
	\renewcommand\tabcolsep{2.0pt} 
	\centering
	\caption{Decoding accuracy(\%)}
	\begin{tabular}
	{
	p{1.5cm}<{\centering} 
 p{1cm}<{\centering} 
	 p{1.5cm}<{\centering} 
  p{1cm}<{\centering}
	p{1cm}<{\centering}
 	p{1cm}<{\centering}
        p{1cm}<{\centering}
	} 
\hline
      
     {Gestures} & {Hold} & {Pat}  & {Poke} & {Rub} & {Tap} & {Tickle}  \\
     
\hline
   {Accuracy} & {$53.1$} & {$34.4$} & {$31.2$} & {$53.1$} & {$31.2$} & {$65.6$} \\
    {Sig.(p)} & {$<0.01$} & {$0.02$} & {$0.045$} & {$0.01$} & {$0.045$} & {$<0.01$} \\

     \hline

    \end{tabular}
\label{tab:gesture}
\end{table}

\subsection{Gesture decoding}

\begin{figure*}
\centering
    \includegraphics[height=7cm]{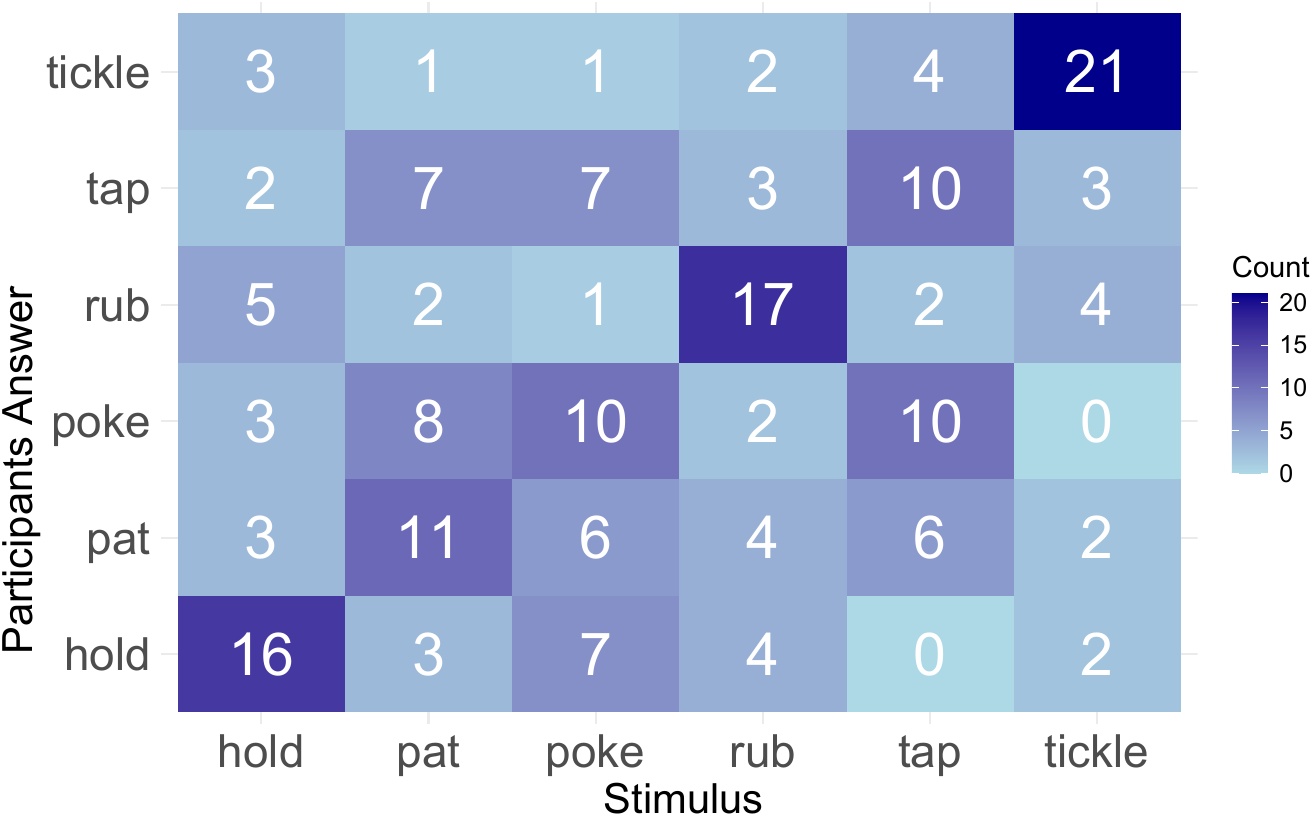}
    \caption{Confusion matrix for touch gestures}
    \label{fig:gesture_confusion}
\end{figure*}

As shown in the Table~\ref{tab:gesture} and Fig.~\ref{fig:gesture_confusion}, the gesture that participants found easiest to decode was \textit{tickle}, followed by \textit{rub}. In contrast, \textit{poke}, \textit{pat} and \textit{tap} were more frequently misclassified and often confused with each other. One possible explanation for this confusion is the limited size of the designed sleeve's touch-sensitive area. Although the 25-motor setup aims to facilitate relative touch perception, the small touch area (6cm by 6cm) on the upper arm may hinder participants from distinguishing significant differences between certain gestures. For instance, while \textit{poke} involves a smaller contact area compared to \textit{pat}, their rhythmic patterns can be similar, as is the case with \textit{tap}. This overlap in tactile cues may lead to confusion and reduce the fidelity of gesture recognition when conveying gestures to participants. The participants' touch gesture decoding accuracy is significantly higher than the chance level of 16.7\% ($t(31) = 7.67, p<0.001$). Overall, participants decoded all touch gestures significantly higher than the chance level, while they could only decode six emotions significantly higher than the chance level.

The confusion matrix for LLM-generated touch gestures shows a markedly different pattern from the emotion results, with overall higher decoding accuracy. Gestures with distinctive execution profiles, most notably \textit{tickle}, \textit{rub}, and \textit{hold}, achieve higher decoding accuracy than the other touch gestures. This suggests either that the LLM produces more stable and recognisable tactile signatures for these actions, or that participants simply find these gestures easier to decode. \textit{Tickle} has the highest decoding accuracy (21) and shows minimal confusion with other gestures, indicating that its characteristic rapid, intermittent dynamics are consistently captured in the generated stimuli. \textit{Rub} also demonstrates strong decoding accuracy (17), reflecting the model’s ability to encode continuous, repetitive contact patterns in a way that matches participant expectations. \textit{Hold} reaches a decoding accuracy of (16), but it is sometimes interpreted as \textit{poke} (7) or \textit{rub} (4). This implies that although the LLM conveys sustained contact, some generated instances may include pressure localisation or temporal micro-structure that makes the sensation feel more dynamic or more localised than a prototypical \textit{hold}. In contrast, \textit{tap}, \textit{pat}, and \textit{poke} show substantially lower decoding accuracy and stronger mutual confusion. \textit{Tap} is often decoded as \textit{poke} (10) and \textit{pat} (6). \textit{Poke} is also confused with \textit{tap} (7), \textit{hold} (7), and \textit{pat} (6). These gestures share brief, localised contact events and differ mainly through subtle cues in timing, force profile, and repetition, which appear to be insufficiently separated in the LLM-generated tactile patterns, leading participants to rely on overlapping perceptual interpretations.
The confusion structure among these gestures is largely symmetric and localized, indicating that misclassifications occur predominantly between gestures with similar physical properties rather than across the entire gesture set. This suggests that the LLM encodes gestures primarily through coarse action schemas—such as sustained versus transient contact or continuous versus intermittent motion—while underrepresenting fine-grained distinctions in execution. Importantly, unlike the emotion confusion matrix, gesture decoding does not show widespread dispersion or category collapse, but instead reveals structured confusions constrained by shared kinematic characteristics.

Overall, these results indicate that the LLM is more effective at generating touch gestures than emotional touch, producing tactile outputs that preserve core action-level distinctions. However, limitations emerge when gestures differ only along subtle physical dimensions, highlighting that language-driven generation captures high-level gesture concepts more reliably than precise execution nuances.

\section{Study 2: Comparison of LLM-Generated and Human Touch Patterns}\label{6_com}

The first study established that LLM-generated affective touch patterns can convey emotional and gestural meaning in a context-free setting, with participants decoding both six emotions and gestures above chance. These findings showed that the generated stimuli were perceptually meaningful, but they did not reveal how the LLM achieved this result. In particular, Study 1 could not determine whether the generated patterns resembled human touch expressions, whether they relied on the same underlying feature structure, or whether the model adopted a different encoding strategy to achieve perceptual decodability. These questions motivate the next step. To move beyond perceptual effectiveness alone, Study 2 compares LLM-generated and human-generated touch at the feature level, allowing us to examine where they align, where they diverge, and what this reveals about the representational strategy underlying LLM-generated affective touch.

\subsection{Human affective touch dataset}

We conducted controlled data collection experiments to record tactile interaction data associated with both touch gestures and emotional expressions, following the experimental protocol described in \cite{ren2024conveying}. Participants first expressed ten different emotions on the left arm of the Pepper robot, and subsequently conveyed six predefined touch gestures. In this study, a 5×5 piezoresistive sensor array was designed to collect pressure data.

Tactile data were collected from 28 participants, each completing three recording rounds. This resulted in a total of 84 tactile recordings (28 participants $\times$ 3 rounds), covering both 6 gesture and 10 emotion conditions. All tactile signals were recorded at a sampling frequency of 45\,Hz, with each recording lasting 10\,s. Which keeps the same with what we feed to the LLM prompt in the first study. The tactile data were stored in CSV format, with each file containing time-series measurements capturing the spatial and temporal characteristics of the touch interactions. The complete visualisation examples are publicly available at their project repository\footnote{\url{https://github.com/qiaoqiao2323/Multi_vibro/tree/main}} \cite{ren2024conveying}.


\subsection{Feature analysis}
Inspired by prior work on affective touch perception \cite{hertenstein2006touch}\cite{ren2024conveying}, we extracted a set of tactile features from each sample of Ren et al's dataset to characterise the intensity, temporal dynamics, and spatial–statistical structure of touch interactions. These features were designed to provide a compact yet informative representation of vibrotactile patterns that is comparable across LLM-generated in Section~\ref{sec:LLM_generated_dataset} and human-generated data.


Intensity-related features capture the overall magnitude of tactile stimulation and include Mean Pressure and Max Pressure, representing the average and peak levels of applied pressure, respectively. These features reflect the strength of the touch signal across the interaction. Variability and dynamic features describe how pressure changes over time. Pressure Variance and Pressure Standard Deviation (Pressure Std) quantify fluctuations in applied pressure, while Pressure Gradient and Rate of Pressure Change capture the temporal rate at which pressure varies, reflecting the dynamism of the tactile interaction. Distributional features characterise the statistical structure of force values. Median Force represents the central tendency of applied force, and Interquartile Range Force (IQR Force) measures the dispersion of the middle 50\% of force values, providing robustness to outliers. Spatial and contact features are represented by Contact Area, which reflects the extent of the tactile region engaged during interaction and provides information about the spatial spread of touch. Temporal features describe the duration and frequency of touch events. Number of Touches (Num\_touches) quantifies how often discrete touch events occur within a 10-second window, while Max Touch Duration, Min Touch Duration, and Mean Touch Duration capture how long individual touch events are sustained. Together, these features provide a multidimensional representation of tactile interactions, enabling quantitative comparison of LLM-generated and human-generated vibrotactile patterns at the feature level.

\subsection{Touch gesture comparison}

\subsubsection{Touch Gesture–Level Structural Alignment}

To examine whether the LLM preserves touch gesture structure, we compared the human-generated touch gestures from 28 participants and the human validated LLM-generated touch gestures (one for each touch gestures). Same as the prompt feed to LLM, we collected six touch gestures that represent distinct embodied interaction patterns, including hold, pat, tickle, rub, tap, and poke, each characterised by specific combinations of force, timing, and spatial contact. As such, gesture-level analysis provides a perspective on social gesture representation that is grounded in action.




As in Study 1, only one LLM-generated stimulus was evaluated for each gesture category, with both LLM-generated and human-produced touch expressions standardised to 10-second sequences. The aim of this analysis was not to characterise variability across repeated LLM generations, but to examine whether an LLM-generated touch stimulus that is interpretable by humans exhibits structural properties comparable to naturally produced human touch expressions.

The selected LLM-generated stimuli had already been validated through human decoding in Study 1, ensuring that the comparison focused on touch patterns that were behaviourally meaningful rather than arbitrary synthetic outputs. The analysis therefore asks where such LLM-generated touch expressions fall relative to the distribution of the 28 human-produced instances for each gesture category. This design enables a controlled feature-level comparison while avoiding additional variance introduced by prompt stochasticity or repeated sampling. The reported results should therefore be interpreted as evidence of structural similarity between validated LLM-generated and human-produced touch patterns, rather than as a characterisation of LLM generative diversity. Evaluating variability across multiple generations, prompt formulations, or persona-conditioned touch styles represents a separate research question for future work.

\begin{figure*}[h]
\centering
    \centering
    \includegraphics[height=10cm]{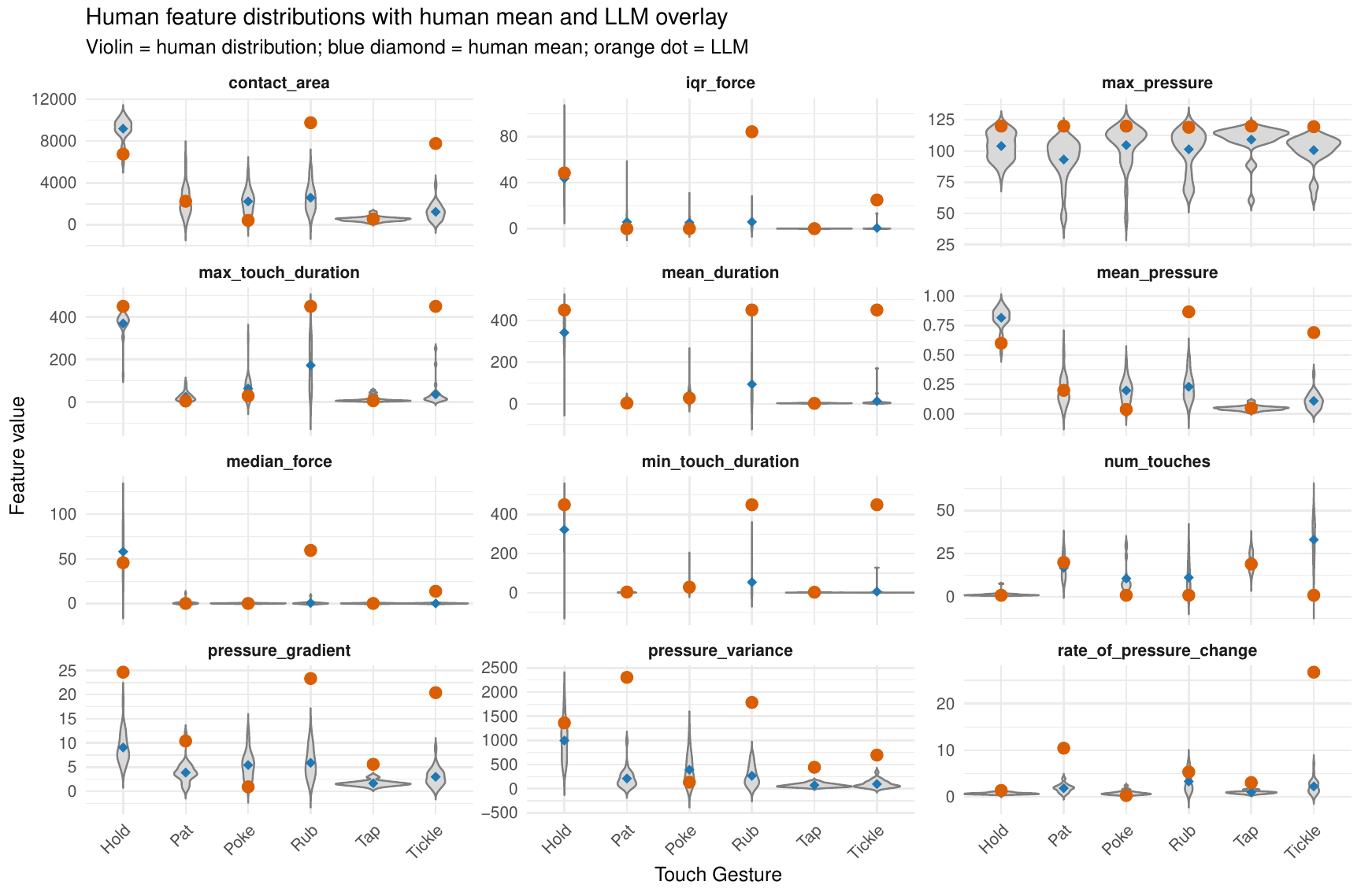}
\caption{Feature analysis for touch gesture comparison between human-generated and LLM-generated touch gestures.}
    \label{fig:Touch_LLM}
\end{figure*}

We conducted a global rank-based analysis across all gesture feature combinations, treating each gesture–feature pair as one observation. Kendall’s rank correlation was computed between human-derived feature values and LLM-generated feature values, capturing whether the relative ordering of touch gestures across features was preserved. The analysis revealed a strong global alignment between human and LLM representations ($Kendall’s~\tau = 0.71$). A permutation test, in which LLM feature values were randomly permuted across gesture–feature pairs, confirmed that this alignment was far outside the null distribution (permutation $p < 1 \times 10^{-4}$), which indicates that the relative ordering of touch gestures across affective features is largely preserved. For example, gestures expressed more intensely or dynamically by human participants tend to be ranked higher by the LLM on features such as \textit{rate\_of\_pressure\_change} (i.e., placed higher in the relative ordering), whereas gentler or more static gestures are consistently ranked lower. However, despite this preserved structure, the LLM does not reproduce the distribution of human expressions in terms of magnitude. Bootstrap analyses showed that LLM-generated feature values frequently fall outside the central range of human variability, reflecting systematic shifts in expressive emphasis, as indicated in Figure~\ref{fig:Touch_LLM}. To characterise how the LLM transforms affective information at the level of touch gestures, we analysed the relationship between human-derived and LLM-generated feature values using a feature-wise linear model. For each feature $f$, we fitted the following model:
\begin{equation}
L_{g,f} = \alpha_f + \beta_f H_{g,f} + \varepsilon_{g,f},
\end{equation}
where $H_{g,f}$ and $L_{g,f}$ denote the human-derived and LLM-generated feature values for touch gesture $g$, respectively. The intercept $\alpha_f$ captures baseline shifts between human and LLM representations, while the slope $\beta_f$ quantifies feature-specific rescaling of expressive magnitude. In this formulation, $\beta_f > 1$ indicates amplification of gesture-related expressive contrast by the LLM relative to human expression, $\beta_f < 1$ indicates compression, and $\beta_f \approx 1$ corresponds to proportional scaling.

\begin{table}[t]
\centering
\caption{Feature-wise linear regression results for touch gesture representations. Slopes ($\beta_f$) quantify feature-specific rescaling of expressive magnitude, while intercepts ($\alpha_f$) capture baseline shifts between human and LLM representations.}
\label{tab:gesture_regression}
\begin{tabular}{lcc}
\hline
\textbf{Feature} & \textbf{Slope $\beta_f$} & \textbf{Intercept $\alpha_f$} \\
\hline
Contact area             & 0.42 & 3318.0 \\
IQR force                & 0.74 & 18.7   \\
Max pressure             & 0.01 & 119.0  \\
Max touch duration       & 1.10 & 107.0  \\
Mean duration            & 1.02 & 145.0  \\
Mean pressure            & 0.42 & 0.30   \\
Median force             & 0.54 & 14.5   \\
Min touch duration       & 0.98 & 164.0  \\
Number of touches        & 0.19 & 4.20   \\
Pressure gradient        & 1.94 & 4.86   \\
Pressure variance        & 0.33 & 1009.0 \\
Rate of pressure change  & 4.51 & 0.44   \\
\hline
\end{tabular}
\end{table}



Feature-wise regression analyses reveal systematic and feature-dependent transformations between human and LLM representations at the level of touch gestures. Dynamic features related to temporal change exhibit clear amplification, with slopes substantially greater than one for rate of pressure change ($\beta = 4.51$) and pressure gradient ($\beta = 1.94$), indicating that the LLM strongly emphasises rapid and dynamic aspects of touch gestures when distinguishing between gesture types.

In contrast, features related to absolute force, spatial extent, and variability show pronounced compression. These include max pressure ($\beta = 0.01$), mean pressure ($\beta = 0.42$), contact area ($\beta = 0.42$), pressure variance ($\beta = 0.33$), and median force ($\beta = 0.54$). Although these features are associated with relatively large intercepts, reflecting elevated baseline values in the LLM outputs, their small slopes indicate that the LLM varies these features only weakly across gestures. In other words, the LLM tends to maintain a consistently high baseline for force- and area-related signals, but does not rely on them as primary dimensions for gesture differentiation.

Temporal duration features exhibit slopes close to unity (e.g., max touch duration $\beta = 1.10$, mean duration $\beta = 1.02$, min touch duration $\beta = 0.98$), suggesting largely proportional scaling between human and LLM representations for sustained contact cues. By contrast, frequency-related features such as the number of touches are substantially attenuated ($\beta = 0.19$), indicating that discrete repetition plays a limited role in the LLM’s gesture encoding strategy.

\subsection{Comparison for emotional expression}

\subsubsection{Global Alignment of Emotional Structure}

To examine whether the LLM preserves the overall structure of emotional expression, we conducted a global rank-based analysis across all emotion–feature combinations. Specifically, we computed Kendall’s rank correlation between human-derived feature values and LLM-generated feature values, treating each emotion–feature pair as one observation.

The analysis revealed a strong global alignment between human and LLM representations ($Kendall's~\tau = 0.59$). A permutation test, in which LLM feature values were randomly permuted across emotion–feature pairs, confirmed that this level of alignment was far outside the null distribution (permutation $p < 1 \times 10^{-4}$). This result indicates that the LLM preserves the relative ordering of emotional expressions across emotions and features to a substantial degree. Importantly, this rank-based measure is invariant to absolute scaling, suggesting that the observed alignment reflects preservation of emotional structure rather than numerical agreement.

To characterise how the LLM transforms affective information at the level of emotional expressions, we analysed the relationship between human-derived and LLM-generated feature values using a feature-wise linear model. For each feature $f$, we fitted the following model:
\begin{equation}
L_{e,f} = \alpha_f + \beta_f H_{e,f} + \varepsilon_{e,f},
\end{equation}
where $H_{e,f}$ and $L_{e,f}$ denote the human-derived and LLM-generated feature values for emotion $e$, respectively. The intercept $\alpha_f$ captures systematic baseline shifts between human and LLM representations, while the slope $\beta_f$ quantifies feature-specific rescaling of emotional expressiveness. Within this formulation, $\beta_f > 1$ indicates amplification of emotion-related expressive contrast by the LLM relative to human expression, $\beta_f < 1$ indicates compression toward a reduced expressive range, and $\beta_f \approx 1$ corresponds to proportional preservation of human affective structure.

\begin{table}[t]
\centering
\caption{Feature-wise parameters of the linear model relating human-derived and LLM-generated representations at the emotion level. The slope ($\beta_f$) captures the degree to which emotional contrasts are amplified ($\beta_f > 1$) or compressed ($\beta_f < 1$) by the LLM, while the intercept reflects systematic baseline shifts.}
\label{tab:emotion_slopes}
\begin{tabular}{lcc}
\hline
\textbf{Feature} & \textbf{Slope $\beta_f$} & \textbf{Intercept} \\
\hline
Contact area             & 1.66  & 2321.0 \\
IQR force                & 0.80  & 13.9   \\
Max pressure             & 2.96  & $-183.0$ \\
Max touch duration       & 1.16  & 206.0  \\
Mean duration            & 1.71  & 213.0  \\
Mean pressure            & 1.66  & 0.206  \\
Median force             & 2.78  & 15.1   \\
Min touch duration       & 2.39  & 220.0  \\
Number of touches        & $-0.11$ & 3.14  \\
Pressure gradient        & 5.38  & $-13.2$ \\
Pressure variance        & 0.18  & 478.0  \\
Rate of pressure change  & 8.65  & $-4.65$ \\
\hline
\end{tabular}
\end{table}


\subsubsection{Emotion-Level Feature Transformation}

Feature-wise analyses at the emotion level reveal a markedly different transformation pattern compared to gesture-level representations. When touch is used to convey emotional states, the LLM systematically amplifies multiple feature dimensions rather than selectively prioritising dynamics alone, as indicated in Table~\ref{tab:emotion_slopes} and Figure~\ref{fig:emotion_llm}

In particular, dynamic features exhibit very strong amplification, with large slopes for rate of pressure change ($\beta = 8.65$) and pressure gradient ($\beta = 5.38$), indicating that the LLM strongly exaggerates temporal dynamics when differentiating emotional expressions. Force-related features are also substantially amplified, including max pressure ($\beta = 2.96$), mean pressure ($\beta = 1.66$), median force ($\beta = 2.78$), and contact area ($\beta = 1.66$). This contrasts sharply with gesture-level results and suggests that, in the context of emotional expression, the LLM treats absolute force magnitude as a salient and reliable cue. Temporal duration features further show moderate to strong amplification (e.g., min touch duration $\beta = 2.39$, mean duration $\beta = 1.71$), indicating that emotional intensity is expressed through prolonged contact in the LLM representation. In contrast, variability- and frequency-related features contribute less to emotional differentiation, as reflected by small or negative slopes for pressure variance ($\beta = 0.18$) and number of touches ($\beta = -0.11$). Taken together, these results indicate that, at the emotion level, the LLM produces a contrast-enhanced and exaggerated representation of touch-based emotional expression, amplifying stable intensity- and dynamics-related cues while down-weighting variability and discrete repetition.

\begin{figure*}[h]
\centering
    \centering
    \includegraphics[height=10cm]{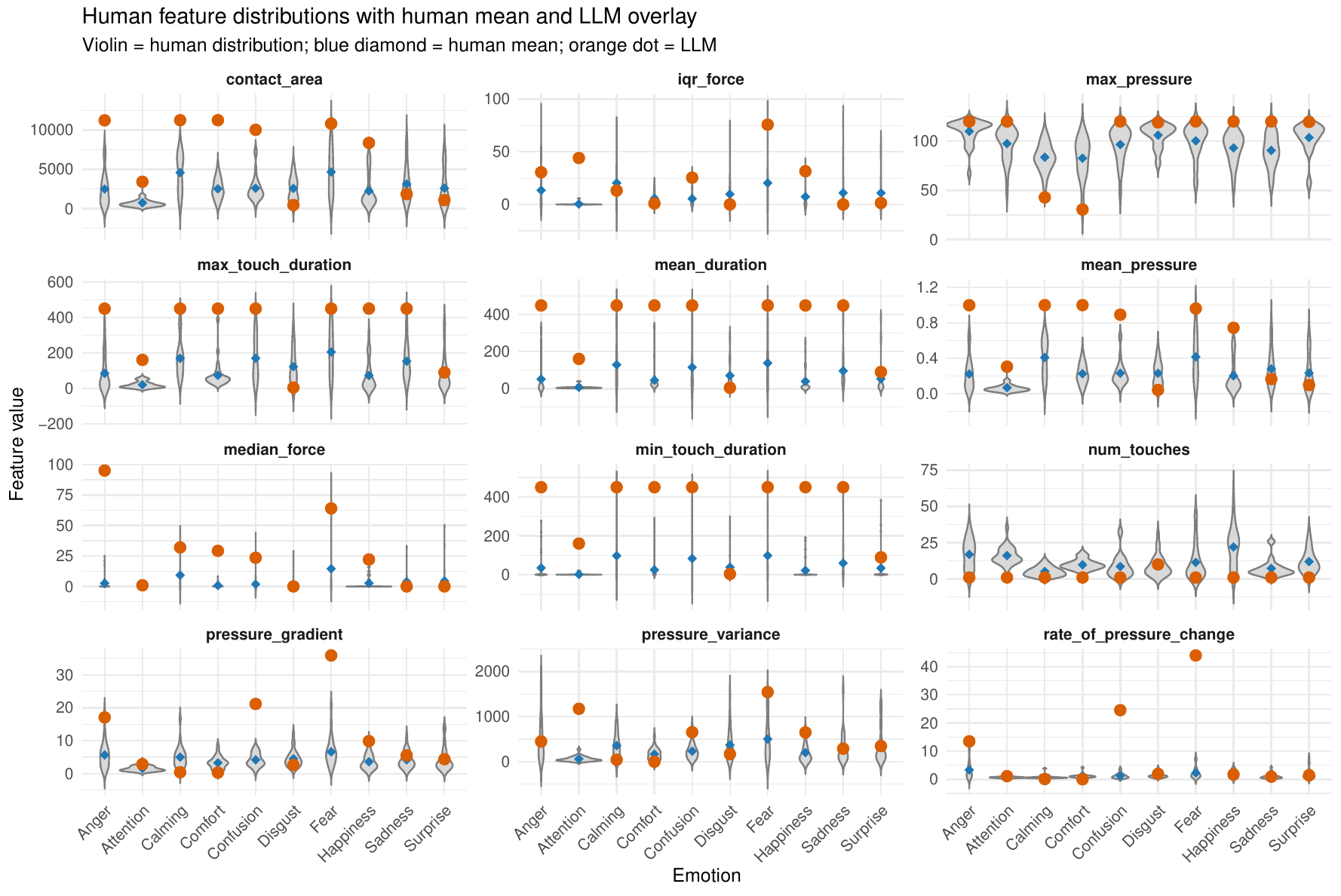}
\caption{Feature analysis for emotional expression comparison between human-generated and LLM-generated touch data.}
    \label{fig:emotion_llm}
\end{figure*}

\section{Discussion}\label{7_discussion}

To address the first research question, in Study 1, we examined whether vibrotactile patterns derived from pressure-based touch expressions generated by a large language model could be reliably perceived by humans as conveying specific emotions and touch gestures. The results show that participants interpreted 60\% LLM-generated emotional expression stimuli and all the generated vibro-tactile touch gesture expressions at accuracy levels significantly above chance, with overall performance comparable to prior studies of human–human tactile communication using mediated or wearable interfaces. This indicates that, despite lacking embodied or tactile experience, the LLM was able to generate vibration patterns that align with human perceptual expectations of affective and gestural touch. Decoding performance varied across categories in ways consistent with known constraints of tactile communication rather than limitations of the LLM itself. High-arousal and affiliative emotions, such as anger, comfort, and calming, were more reliably identified, reflecting the dominant role of intensity and temporal dynamics in tactile emotion perception. In contrast, emotions such as confusion and disgust were more difficult to decode and did not consistently exceed chance, likely because they rely on contextual or introspective cues that are difficult to convey through touch alone. A similar pattern was observed for touch gestures. Gestures with salient temporal or dynamic characteristics (e.g., tickle, rub) were decoded more accurately than those differing primarily in contact area or rhythm (e.g., poke, pat, tap). Given the limited spatial resolution of the wearable sleeve, this outcome is expected and aligns with prior findings that temporal structure often outweighs fine-grained spatial detail in vibrotactile gesture recognition.

To address the second research question regarding how LLM-generated patterns compare with human touch expressions, the second study examined the relationship between LLM-generated vibrotactile patterns and human-generated touch expressions at the feature level. Global rank correlations revealed strong alignment between LLM-generated and human-generated patterns for both emotions and gestures, indicating that the relative ordering of categories across tactile features is largely preserved. This suggests that the LLM captures population-level regularities in how different emotions and gestures relate to one another in the tactile feature space, rather than producing arbitrary or unstructured patterns. Importantly, this alignment reflects preservation of relational structure rather than numerical equivalence, as the rank-based analysis is insensitive to absolute scaling.

At the same time, feature-level analyses revealed systematic differences in expressive realization. Compared to human touch, LLM-generated patterns often occupied more extreme regions of the feature space, reflecting consistent shifts in magnitude and emphasis across multiple tactile dimensions. These deviations indicate that while the LLM reproduces the shape of human touch representations, it does not replicate their distributional properties or absolute feature values. Instead, human touch expressions exhibit broader dispersion and heterogeneity, shaped by embodied constraints and individual differences, whereas the LLM produces more regularized and contrast-enhanced representations.

Notably, this pattern held across both emotional expressions and touch gestures, supporting the conclusion that the LLM operates as a population-level abstraction mechanism. It preserves the relational structure that supports perceptual discriminability, while recentring expressions around stable, generalized templates. Together, these findings demonstrate that LLM-generated vibrotactile patterns are structurally aligned with human's approach to touch through vibro-tactile medium, yet systematically transformed in ways that favour consistency and separability over faithful reproduction of human expressive variability.

As for the third research question regarding which tactile feature dimensions the LLM emphasizes or deemphasizes compared to human touch expression, the findings reveal a clear distinction between gesture-level and emotion-level representations of touch in the LLM, indicating that the model adopts different feature-weighting strategies depending on the communicative role of touch. At the gesture level, the LLM largely preserves the relational structure among gesture types while selectively emphasizing dynamic and temporal features. In contrast, absolute force-, spatial-, and frequency-related features are compressed, suggesting a normalization strategy in which gesture identity is encoded through stable, discriminative cues rather than through detailed reproduction of human execution variability.

When touch is used to express emotional states, the LLM exhibits a markedly different transformation pattern. Emotion-level analyses show systematic amplification across multiple feature dimensions, including force magnitude, temporal duration, and dynamic change. Rather than prioritizing dynamics alone, the LLM jointly exaggerates intensity- and duration-related cues, producing more extreme and highly contrastive emotional expressions. This suggests that, relative to human touch, emotional touch representations in the LLM involve broader amplification across feature dimensions, whereas gesture representations favour abstraction and structural stability.

Importantly, this divergence should not be interpreted as a failure to model human touch behaviour. Human emotional touch is inherently heterogeneous and constrained by biomechanical, physiological, and comfort-related factors. In contrast, the LLM operates without embodied constraints and therefore generates representations that are not limited by human motor feasibility. The observed amplification of emotional features can thus be understood as a form of prototypicalization, in which expressions are re-centered around idealized, high-contrast representations that emphasize category-level distinctions. In this sense, the LLM prioritizes what is most informative for distinguishing emotional states, rather than how those states are physically realized by individual humans. In addition, Price \textit{et al.} explored the vibro-tactile expressions,  which suggest that vibration alone has limited capacity to convey discrete emotions with high specificity. Within this context, the present work focuses specifically on vibration as an isolated tactile communication channel, rather than the broader multimodal properties of interpersonal touch, such as skin deformation, temperature, movement trajectory, or sustained physical contact. This limitation suggests that vibration may be better suited to conveying lower-dimensional affective parameters rather than distinct emotion categories. For example, instead of encoding discrete emotional states such as sadness or calmness directly, vibration may communicate underlying affective dimensions such as intensity, heaviness, urgency, or activation level. A calmer touch may be characterised by lighter, slower, and more stable stimulation, whereas a sad touch may involve greater perceived weight or sustained vibration. Variations within the same emotional family may also be reflected through parametric modulation, such as differences in intensity between pensive sadness and intense distress. This perspective suggests that vibration-based affective communication may operate more effectively through continuous affective parameter spaces rather than categorical emotion encoding~\cite{Price22touch}.

In addition, a further factor that may have influenced the observed differences is the physical embodiment of the robotic platform used for human touch data collection. Unlike natural interpersonal touch, where interactions occur on compliant human skin with underlying soft tissue deformation, the human touch expressions in this study were performed on the robot’s upper arm, which presents a more rigid and artificial interaction surface. Such material differences may alter how participants naturally express touch gestures. For example, gestures such as rubbing, holding, or patting may be performed differently on a hard robotic surface compared with direct human touch, where compliance, deformation, and richer tactile feedback shape the interaction dynamics.

In addition, participants may have adopted more cautious interaction strategies when touching the robot, either consciously or unconsciously, due to concern about damaging the platform or uncertainty about how much force was appropriate. The relatively small sensing area and fixed interaction location on the upper arm may have further constrained the natural spatial extent and movement patterns of touch expressions. As a result, the human reference patterns used in this comparison should be interpreted as robot-constrained human touch behaviours rather than unconstrained interpersonal touch expressions. Some of the observed discrepancies between LLM-generated and human-produced patterns may therefore reflect embodiment-related constraints in the data collection setup, rather than limitations of the LLM generation process alone.

\subsection{LLM-Driven semantic framework for affective touch generation}

We demonstrate that the proposed LLM prompting approach translates high-level semantic intent into actuator-level motor representations. The model captures temporal structure, spatial distribution, intensity modulation, and motion dynamics, enabling the generation of generalisable emotional expressions and touch gestures. The same underlying logic extends beyond vibrotactile output and can be applied to other actuator modalities. Building on this capability, we propose a unified framework that guides the transformation from abstract affective intent to device-agnostic interaction primitives and, subsequently, to hardware-specific control signals. This design separates semantic reasoning from physical realisation, supporting consistency, scalability, and cross-platform deployment of affective touch generation. The proposed framework consists of three conceptual layers: (1) an affective intent space, (2) an interaction generation space, and (3) an actuator rendering space. Rather than directly designing actuator-level signals, the framework reformulates affective touch generation as a structured transformation process, where affective intent is progressively translated into executable representations and subsequently rendered into hardware-specific control signals.

The interaction generation layer is instantiated through a chain of prompt mechanisms that guide the LLM to translate semantic representations into actuator signals. Specifically, a two-stage chained prompting process is employed. In the first stage, affective intent (e.g., emotion or valence–arousal) or touch gestures is decomposed into descriptive touch characteristics through semantic reasoning, capturing temporal, intensity, spatial, and motion aspects. In the second stage, these descriptions are transformed into executable, actuator-conditioned code that can be directly run to generate tactile data under specified hardware configurations. The generated code serves as an intermediate, executable representation that bridges semantic intent and physical realization. This design enables flexible adaptation across heterogeneous actuators by conditioning generation on actuator specifications, while preserving the underlying affective structure. Importantly, LLMs are not used as signal generators, but as semantic-to-executable compilers that translate affective intent and actuator constraints into runnable tactile generation programs via chained prompting.

\begin{figure*}[h]
\centering
    \centering
    \includegraphics[height=7cm]{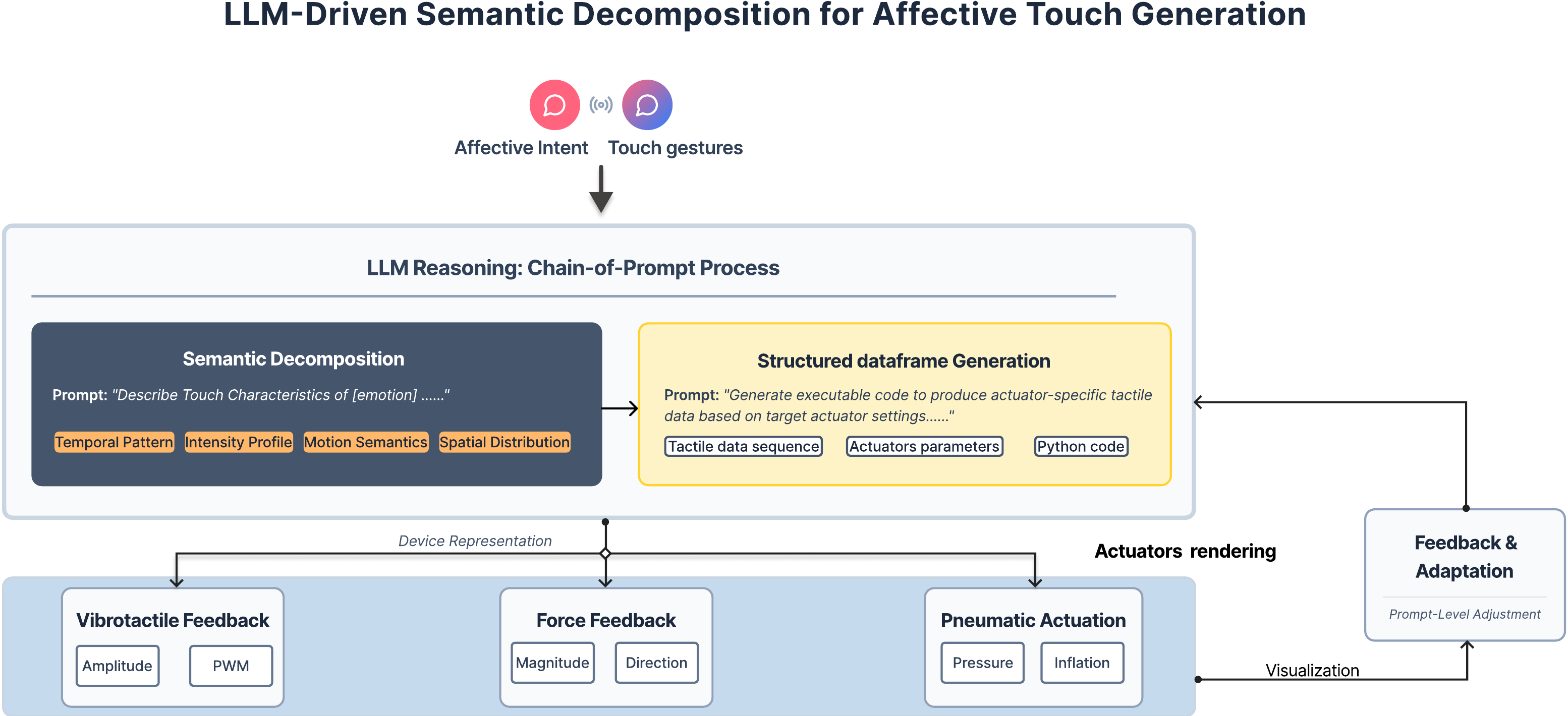}
\caption{LLM-driven semantic decomposition for affective touch generation.}
    \label{fig:emotion_llm}
\end{figure*}

The proposed framework assumes that affective touch can be represented as spatiotemporal patterns, which is well aligned with vibrotactile signals used in this work. However, this assumption does not hold equally across all haptic modalities. In particular, thermal feedback and other state-based cues, such as sustained pressure or enclosure, often operate through changes in an overall bodily or affective state rather than through fine-grained spatial patterning. In previous work, temperature is primarily used as a continuous dimension to convey affective qualities, such as warmth, comfort, or distance, rather than forming structured spatiotemporal patterns \cite{Price22touch}. Although temperature can change rapidly in some cases, its affective meaning is typically conveyed through the direction, magnitude, and temporal profile of change (e.g., warming, cooling, or sustained warmth), rather than discrete spatial or temporal configurations. As a result, directly extending the current pattern-based generation pipeline to such modalities may be inappropriate.

These observations suggest that different forms of affective touch may require different generation strategies. Unlike vibration, which relies on dynamic patterns, modalities such as temperature may be better represented as continuous changes in affective states, including valence, arousal, intimacy, and relational context. For example, an LLM could first identify the intended affective state and then translate it into specific temperature parameters, such as whether the temperature should increase or decrease, how quickly it should change, its maximum level, and its duration. Future work could therefore explore a dual-channel framework that combines dynamic pattern generation (e.g., vibration) with state-based modulation (e.g., temperature), allowing generative systems to express a broader range of affective touch experiences.

\subsection{Implication}

Many researchers have explored haptic strategies that leverage touch as a communication modality. For instance, Ran \textit{et al.} employed a 5 × 5 spring driven pins array similar to the one used in our work and proposed amplification strategies to achieve a more perceptually uniform touch distribution across pins \cite{zhou2025shape}. Earlier work by Ju \textit{et al.} mapped audio amplitude directly onto vibration intensity to convey emotional information \cite{ju2021haptic}. Notably, this approach primarily preserved pressure-related features while largely ignoring spatial patterns of stimulation. Despite this simplification, participants were still able to decode emotions with relatively high accuracy. This finding aligns with a broader body of research showing that pressure-related features, such as intensity and temporal dynamics, play a central role in affective touch perception, even in the absence of rich spatial information. Complementing this line of work, Ju \textit{et al.} demonstrated substantial individual differences in touch expression and perception, highlighting the inherently subjective nature of affective haptics \cite{ju2025haptic}. Taken together, these studies suggest that while spatial patterns and actuator configurations can enrich tactile communication, pressure-related cues constitute a dominant and robust channel for conveying affect. This observation directly corresponds to the strategies implicitly learned by the LLM in our study, which prioritizes pressure dynamics when generating affective haptic patterns. From this perspective, the LLM does not merely reproduce arbitrary vibration layouts, but appears to internalize and operationalize key principles of affective touch identified in prior human-centered research.

Beyond affective intensity, touch gestures have been widely studied as a structured communication channel with distinct semantic content. In Study 1, the LLM prompt explicitly parameterized gestures along temporal, spatial, motion, and intensity dimensions. Notably, these dimensions closely align with features used in prior gesture decoding research. Early work focused on constructing touch-gesture datasets, such as CoST and HAART, to capture diverse social touch interactions \cite{albawi2018social}\cite{jung2015touch}. Subsequent studies explored gesture recognition using features such as maximum pressure, contact area, and repetition frequency, achieving around 56\% accuracy \cite{hughes2015detecting}. More advanced approaches extracted higher-level representations of touch dynamics, including statistical pressure distributions, motion history descriptors, and multiscale spatiotemporal features, reaching up to 59.5\% accuracy \cite{gaus2015social}. Later work further showed that contact duration, rhythm, repetition, and motion continuity are key factors in gesture interpretation \cite{andreasson2018affective}\cite{teyssier2020conveying}. In haptic and robotic systems, gestures such as tapping, stroking, and pressing can be effectively conveyed through simplified temporal patterns, even when spatial detail is reduced \cite{salminen2008emotional, rantala2013touch, salvato2021data}. This alignment provides a direct explanation of our results. Despite not being explicitly trained on tactile datasets, the LLM-generated patterns achieved reliable gesture decoding, suggesting that the model implicitly organizes touch representations along these same feature dimensions. Consistent with prior findings, our results show that gesture confusions are primarily driven by similarities in temporal structure and intensity rather than precise spatial overlap. This indicates that the LLM prioritizes temporally and dynamically salient features, which in turn leads to amplified separability between gestures in the generated patterns.

At the same time, individual differences and contextual factors have been shown to substantially influence how touch gestures are produced and interpreted \cite{ju2025haptic, ren2025situated}. This variability challenges rule-based or manually designed gesture mappings, which often struggle to generalize across users and interaction contexts. In this respect, our findings indicate that the LLM-generated touch gestures capture stable, higher-level regularities, such as rhythm, intermittency, and temporal emphasis, rather than attempting to reproduce literal human motion paths. This suggests that the model learns a compressed, gesture-level representation of touch communication that aligns with prior empirical evidence on how humans perceive and categorize tactile actions.

The findings suggest that LLM-generated vibrotactile patterns can serve as an effective design resource for communicating affective cues in mediated and human–robot interaction, and our proposed prompt provides a way to generate affective touch efficiently instead of gathering it from participants. By abstracting population-level regularities in human touch, the LLM produces tactile patterns that are perceptually robust, interpretable across users, and well-suited for applications that require consistency and scalability, such as social robotics, assistive technologies, and affective feedback systems. From a design perspective, this makes LLM-generated patterns particularly valuable as baseline or default representations of affective and gestural touch. However, the same population-level generalization that enables robust decoding also introduces important design considerations. Human touch expression in real-world settings is highly diverse, context-sensitive, and often less extreme than the contrast-enhanced patterns generated by the LLM. As a result, purely LLM-driven tactile expressions may not adequately reflect individual preferences, embodied constraints, or situational subtleties. In affect-sensitive contexts, this mismatch could limit the system’s ability to respond to personal needs or to accommodate non-normative forms of expression. Furthermore, reliance on generalized tactile templates may implicitly encourage stereotypical representations of affective touch, potentially shaping user expectations toward a narrow set of ``canonical'' expressions. This raises the risk that users may feel implicitly constrained to interpret or express emotions in ways that align with the system’s generalized patterns, rather than their own lived experience.

These observations highlight the importance of designing LLM-driven tactile systems that go beyond generalized pattern generation by incorporating different personas and contextual information. However, it remains difficult for robots and interactive systems to infer a user’s persona or situational context in real time, and such adaptation often requires prolonged interaction to learn user preferences. At this stage, rather than treating LLM outputs as final expressions, they may be better understood as population-level priors that can be adapted, modulated, or personalized through user input, contextual cues, or adaptive calibration. Incorporating mechanisms for individual adjustment and participatory design may help balance the robustness of LLM-generated touch with the richness and variability of human affective expression.

\subsection{Limitations and future work}

Several limitations of the present study should be acknowledged. First, the study includes a behavioural evaluation with 32 participants using a vibrotactile array, demonstrating that the generated patterns can be decoded by human users. However, while this provides empirical support for interpretability, the evaluation does not fully capture longer-term usability or ecological validity. Future work should examine comfort, fatigue, safety, and adaptation effects during extended interactions and across more diverse user populations.

Second, while the LLM reliably preserves relational structure across gestures and emotions, our results indicate a systematic reduction of expressive diversity through feature normalisation and contrast enhancement. This strategy may be effective for maximising separability in abstract representation spaces, but it risks oversimplifying the rich variability present in human touch behaviour. Human tactile expression is inherently heterogeneous and shaped by individual factors such as physical ability, cultural background, sensory sensitivity, and prior experience.

Relatedly, this raises concerns regarding inclusivity and fairness when such models are applied across diverse populations. Individuals with disabilities, motor impairments, chronic pain, or atypical sensory processing may express touch gestures or emotional states in ways that deviate substantially from the statistical norms learned by the model. By prioritising idealised and high-contrast representations, the LLM may implicitly privilege majority or able-bodied expression patterns, potentially marginalising alternative forms of tactile communication.

In addition, the present study evaluates only a single LLM configuration, using one model architecture, one prompting strategy, and fixed generation parameters. The variability is assessed relative to human distributions, not across multiple LLM realizations. As such, it remains unclear to what extent the observed transformations reflect general properties of large language models, versus artefacts of a specific model or prompt design. Without systematic comparisons across models, prompts, and decoding settings, the robustness and generalisability of the findings cannot be fully established. Our goal is not to benchmark or compare different language models or prompting strategies, but to examine whether language-based generative models, in principle, can produce vibrotactile patterns that are interpretable by humans and how such patterns relate to human touch expressions. Conducting full behavioral evaluations for multiple models or prompts would be prohibitively costly and would shift the focus from representational analysis to model comparison, which lies outside the scope of this work.

Finally, the analyses cannot disentangle whether the LLM has acquired an understanding of affective meaning in touch, or whether it is primarily reproducing statistical regularities present in the training data. The preservation of structural ordering and amplification of salient features may arise from learned co-occurrence patterns rather than from grounded representations of emotional or expressive intent. Addressing this distinction will require future studies that incorporate multiple models, controlled prompt manipulations, and behavioural or user-centred evaluations to assess whether LLM-generated touch representations align with human interpretation and experience.

Future work should therefore explore how LLM-derived touch representations vary across architectures and prompting strategies, and how they can be constrained by embodiment, personalisation, and participatory design. Such efforts will be essential to ensure that LLM-driven touch systems support diverse users and move beyond pattern replication toward meaningful, context-sensitive interaction.

\section{Conclusion}

This study demonstrates that large language models can generate vibrotactile patterns for emotions and touch gestures that are interpretable by humans when deployed on a wearable sleeve with a 5×5 vibration motor grid. In the behavioural decoding study, participants identified both emotions and gestures from LLM-generated stimuli at rates significantly above chance, indicating that language-based generation can yield haptic signals that function as communicative affective cues.

Crucially, the second study shows that the LLM does not simply reproduce human touch features but instead applies a systematic encoding strategy: it preserves the most recognizable feature structures while amplifying their differences, resulting in cleaner and more decodable patterns. Global rank-based results indicate that the LLM largely preserves the relational structure of human touch expressions, for example, how emotions and gestures are organized relative to each other in the tactile feature space. However, feature-level analyses reveal marked differences in expressive realization: for emotional expressions, the LLM tends to amplify contrasts by jointly increasing intensity- and duration-related cues and enhancing dynamic changes, producing more extreme, high-separability patterns. In contrast, at the gesture level, the LLM more strongly normalizes the representation by prioritizing temporal and dynamic signatures while compressing absolute force-, spatial-, and frequency-related information, resulting in more stable and abstract gesture templates. These transformation strategies help explain why LLM-generated patterns can be reliably decoded at the population level, while also highlighting where LLM-driven touch may depart from natural human expression. Human touch is inherently heterogeneous and constrained by biomechanical and comfort-related factors, whereas the LLM operates without human biomechanics constraints and may therefore converge on idealized, contrast, enhanced representations—particularly for emotions, rather than the nuanced variability observed in real interactions. Consistent with known modality limits, emotions such as confusion and disgust were not reliably decoded above chance, and fine-grained gestures such as poke, pat, and tap remained challenging under the spatial constraints of the sleeve and the format of conveying information by vibration. Vibration here may not be the most effective means of conveying those gestures. 

Overall, LLM-generated tactile patterns appeared more exaggerated than the human-collected tactile samples, with several feature dimensions extending beyond the observed human range. One possible explanation is that generic prompting encourages abstraction toward semantically prototypical touch patterns rather than socially constrained human expressions. The constrained vibration-based rendering platform may also amplify some of these transformations. Despite these differences, participants could still decode many generated signals above chance, suggesting that such abstracted tactile patterns may have potential as a communication channel, these findings position LLMs as a promising generative tool for scalable affective haptic design, while emphasizing that their strength lies in capturing population-level structure and optimizing category separability, not in reproducing the diversity and feasibility constraints of human touch. Future work should explore how to combine LLM-derived priors with contextual grounding, embodiment constraints, and personalization mechanisms to support richer and more naturalistic tactile communication.

\bibliographystyle{acm}
\bibliography{references}
\vfill\pagebreak

\end{document}